\documentclass[]{fairmeta}

\usepackage{amsmath}
\usepackage{amssymb}
\usepackage{tabularx}
\usepackage{array}
\usepackage{float}
\usepackage{longtable}
\usepackage{upquote}
\usepackage{fancyvrb}
\AtBeginDocument{\expandafter\def\expandafter\UrlBreaks\expandafter{\UrlBreaks\do\a\do\b\do\c\do\d\do\e\do\f\do\g\do\h\do\i\do\j\do\k\do\l\do\m\do\n\do\o\do\p\do\q\do\r\do\s\do\t\do\u\do\v\do\w\do\x\do\y\do\z}}
\DeclareUnicodeCharacter{2212}{\ensuremath{-}}
\DeclareUnicodeCharacter{2248}{\ensuremath{\approx}}
\DeclareUnicodeCharacter{2192}{\ensuremath{\rightarrow}}
\DeclareUnicodeCharacter{00D7}{\ensuremath{\times}}
\DeclareUnicodeCharacter{00A0}{~}


\title{The Anatomy of AI-Assisted Mathematical Discovery: What Works, What Fails, and Why}

\author{Tuyen Tran}
\author{Raffay Hamid}

\affiliation{Meta}

\abstract{AI systems now produce proofs of celebrated conjectures, among them a Lean-checked proof of the Riemann hypothesis. Yet such results come from the strongest systems, some unreleased, on prominent problems, and do not show how often publicly available agents improve a field's open problems, which ones will yield, or why the rest resist. We address this gap with a prospective audit in which two publicly available frontier coding agents, Claude Code with Opus 5.5 and Codex with GPT-6.1 Sol, tried to improve entries sampled at random from thirteen public tables of best-known constructions in nine areas of mathematics. Every result was checked exactly by programs, re-checked with third-party libraries and compared with the newest public records. First, the agents often improved randomly chosen entries but rarely the classic benchmarks of each field, even with longer runs. They set 388 new records. With one short 90-minute session on each of 1,796 entries, they improved 34\% of the least-studied entries and 10\% of the most-studied ones, but only 2\% outside two covering tables that classical search is still revising. One session each improved none of 50 classic benchmarks chosen in advance, and sessions of 12 to 24 hours on well-studied entries improved only one. Second, success was predictable. Predictions fixed before the runs ranked two batches of 240 random open entries from the code tables with AUC 0.83 and 0.84, driven mainly by how far a record is from its proven bound and from the trend of its neighbouring entries. Third, runs that succeeded chose a known algebraic structure early, checked their candidates exactly from the start and repaired the result locally, and most records came within 30 minutes. Runs that failed stalled at records that may already be optimal, stayed close to standard constructions, or lacked a needed tool or idea. Installing missing solvers or withholding published starting constructions did not raise the number of records. Finally, even with this simple setup, the agents broke long-standing records, most of them in longer runs. They found a 73-vertex graph of maximum degree 5 and diameter 3 that beats a record from 1998, and ways to multiply seven shapes of small matrices with fewer multiplications than previously known, five of them where a 1971 construction had been the best known. Together, these results show predictable progress where records leave room for improvement, a frontier on well-studied entries that resists more effort, and capabilities that agent development could target, such as imposing structure early, changing the representation rather than searching longer, and judging their own failures reliably.}

\date{\today}
\correspondence{Tuyen Tran at \email{tranx@meta.com}}

\begin{document}

\maketitle

{\setlength{\intextsep}{0pt}\setlength{\abovecaptionskip}{4pt}
\begin{figure}[H]
  \centering
  \includegraphics[width=0.58\linewidth]{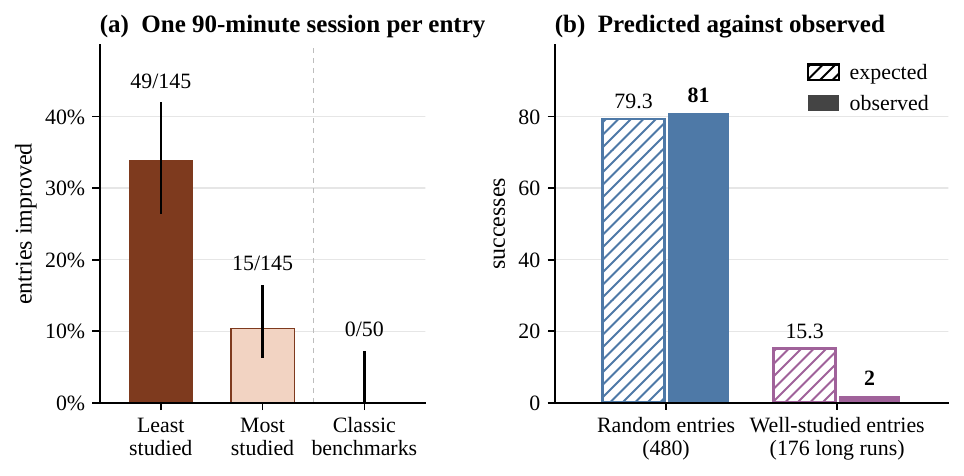}
  \caption{\textbf{Overview of the main results.} (a) Share of entries improved with one 90-minute session per entry, for the least-studied and most-studied entries of eleven tables, and for the 50 classic benchmarks, with 95\% intervals. (b) Successes expected from the predictions fixed before the runs, against those observed.}
  \label{fig:1}
\end{figure}}

\section{Introduction}
\label{sec:1}

AI systems have already produced recognised advances, including larger cap sets, faster matrix-multiplication schemes and better constructions in analysis, combinatorics and geometry \citep{romeraparedes2024mathematical,fawzi2022discovering,novikov2025alphaevolve,georgiev2025mathematical}. In 2026 they reached the most celebrated problems. Lean-based agents resolved nine of 353 attempted Erd\H{o}s problems in one evaluation \citep{tsoukalas2026advancing}, and a Lean proof by another system settled Erd\H{o}s Problem \#728 \citep{sothanaphan2026resolution}. Claude agents formalised the proof of Fermat's Last Theorem in eleven days \citep{anthropic2026formalizing}. OpenAI reported finite-time blowup for the forced Navier--Stokes equations, found by about 10,000 agents \citep{openai2026finite}. On 20 November 2026, a proof of the Riemann hypothesis, written with Claude, was released as a Lean library that the Lean community has certified \citep{alpoge2026remark}. These results show what the strongest systems can reach on problems chosen for their importance. However, they do not show how often publicly available agents succeed across the open problems of a field, which problems will yield, or why the rest resist.

Public tables of best-known constructions make mathematical progress measurable. They record the largest minimum distances of error-correcting codes, the smallest covering designs and covering arrays, the densest circle packings and the fewest multiplications in known matrix-multiplication schemes \citep{grassl2026bounds,brouwer2026tables,coveringrepository2026covering,colbourn2026covering,specht2026packomania,sedoglavic2026collection}. A program can check a candidate exactly, so these tables give a direct test of AI-assisted discovery. An agent must produce a valid construction that strictly beats the record.

Two difficulties stand in the way of such a measurement. First, a best-known value does not by itself mark the limit of what is possible. Some entries have resisted decades of specialised search. Others inherit their values from general constructions or neighbouring entries and have received little attention. Both appear as records, and improving either advances the table, but improving a long-resisted entry and improving a neglected one need not call for the same ability from an agent. Second, a failure can reflect the problem, the method or the resources committed. Recent evaluations on open problems have begun to measure AI systematically \citep{adamczewski2026oeis,jenne2026beyond}, but they do not separate how hard an entry is from how much attention it has received, and they do not test why attempts fail.

We therefore run a prospective audit of two publicly available frontier coding agents, Claude Code with Opus 5.5 and Codex with GPT-6.1 Sol, on thirteen public tables in nine areas of mathematics. Before the runs of each table, we list its open entries, those not known to be optimal, score each entry from the table's own evidence, sample entries at random within score groups, fix a core of classic benchmarks where a rule can be stated, and record a prediction for each sampled entry. Each run gives an agent one entry in one session with a 90-minute time limit, eight CPU cores and a limit on model usage. A program checks every candidate exactly, and we compare each new record with the newest table, public claims and recent papers. We keep every failure, compare the agents with earlier models and with a specified classical search on the same entries, and test explanations for failure by changing one condition and running again. Finally, we test whether much longer runs with targeted help can improve the classic benchmarks.

Our contributions are as follows.

\begin{enumerate}
  \item \textbf{We build a prospective audit of publicly available AI agents on open mathematical records.} Before any run, we fixed which entries to try and what we predicted for each. Every result passed two separately written exact checks and a re-check with widely used third-party libraries. We compared each new record with the newest tables, public repositories, a leaderboard and recent papers. Across thirteen tables in nine areas, the agents set 388 records that no one had matched or beaten by 10 December 2026.
  \item \textbf{We show which entries the agents improve and that we can predict their success in advance.} With one 90-minute session per entry, the agents improved 34\% of the least-studied entries but only 10\% of the most-studied ones, and none of 50 classic benchmarks chosen in advance. Outside two covering tables, they improved only 2\% of the most-studied entries, and sessions of 12 to 24 hours on well-studied entries improved one, where our predictions expected about 15 successes. On random entries the predictions worked well, with AUC 0.83 on 480 entries and 0.61 across the ten tables they had not seen (0.80 on the five where it worked), mainly from how far a record is from its proven bound and from nearby records.
  \item \textbf{We find that stronger models were the main reason these records became reachable.} On the same entries, the current models, Claude Opus 5.5 and GPT-6.1 Sol, succeeded in 89 of 192 sessions, while earlier and smaller models of the same families (Claude Opus 4.6 to 4.8, Claude Haiku 4.5, GPT-5.6 Sol and GPT-5.6 Luna) succeeded in 19 of 480. A classical search method that we specified, given the same local computation and time, improved none of 120 entries on which the agents improved 18. Sessions five times longer improved only 6 of the 54 entries that a 90-minute session had not improved.
  \item \textbf{We test why attempts fail by changing one condition at a time.} Runs that succeeded built on a known algebraic structure from the start, searched the smaller space with a fast exact check and repaired the result locally. Runs that failed stalled at the record, stayed near the standard construction or lacked a tool. When we changed two of these conditions, giving the agents the solvers they asked for and removing the published starting constructions, the outcomes did not change.
  \item \textbf{We show that, even with this simple setup, the agents set 388 new records and broke long-standing ones. The long-standing ones include a graph of maximum degree 5} and diameter 3 on 73 vertices, the first improvement to that entry since 1998, and seven matrix-multiplication rank upper bounds, five of them for formats where the count of a 1971 construction had been the best known.
\end{enumerate}

Figure~\ref{fig:1} summarises the main results. The rest of the paper proceeds as follows. Section~\ref{sec:2} reviews related work. Section~\ref{sec:3} describes the tables, the scores and the agents, and Section~\ref{sec:4} describes how every record was verified and checked for novelty. Section~\ref{sec:5} measures how many entries the agents improve and which ones, and Section~\ref{sec:6} tests what predicts this. Section~\ref{sec:7} compares model versions, a classical search and longer runs. Section~\ref{sec:8} examines why attempts succeed or fail and tests the explanations, and Section~\ref{sec:9} directs a campaign at the classic benchmarks. Section~\ref{sec:10} describes selected records, Section~\ref{sec:11} gives the discussion and limitations, and Section~\ref{sec:12} concludes.

\section{Related work}
\label{sec:2}

Earlier work shows what AI systems achieve on problems that the researchers selected. Recent evaluations have begun to measure AI on samples of open problems, but none combines all the design features of this audit (Table~\ref{tab:1}). We review five lines of work.

\textbf{AI-assisted discovery in mathematics.} Program search with language models has produced new constructions in combinatorics and analysis \citep{romeraparedes2024mathematical,novikov2025alphaevolve,georgiev2025mathematical}. Neural and reinforcement-learning methods have found counterexamples and new matrix-multiplication algorithms \citep{fawzi2022discovering,wagner2021constructions,charton2024patternboost}, and flip-graph searches without learning have matched or improved many of these schemes \citep{kauers2023flip,moosbauer2025flip}. These works report the best results their methods reached on hand-picked problems. We instead sample entries at random from public tables, report failures as well as successes, fix predictions in advance and use publicly available agents without problem-specific engineering.

\textbf{AI and mathematical proof.} AI systems came close to gold-medal level in olympiad geometry \citep{trinh2024solving}, reached silver-medal standard at the 2024 International Mathematical Olympiad with formally verified proofs \citep{hubert2026olympiad} and reached gold-medal standard in 2025 \citep{luong2025advanced,wei2025announcement}. Language models have since been applied to research problems. Several Erd\H{o}s problems reported as solved turned out to have overlooked solutions in the literature \citep{bloom2026erdos}. Later in 2026 such systems were reported to settle problems of the first rank. The reports cover finite-time blowup for the Navier--Stokes equations, first with a finely tuned external force and then without forcing \citep{openai2026finite}, claimed refutations of the Exponential Time Hypothesis \citep{mithardnessgroup2026eth}, the local smoothing and Kakeya conjectures \citep{openai2026mathematical}, and the Riemann hypothesis, whose Lean proof the Lean community certified, although its written argument remains unverified \citep{alpoge2026remark}. AI agents also formalised Fermat's Last Theorem in Lean \citep{anthropic2026formalizing}, and Lean-based agents resolved nine of 353 attempted Erd\H{o}s problems \citep{tsoukalas2026advancing}. The overlooked Erd\H{o}s solutions show our theme from another side. A problem can remain listed as open after a solution has appeared in the literature. We study constructions that improve a numerical record and that a program can check exactly, and we measure how much of a record can be improved.

\textbf{Record tables and their maintenance.} The tables we analyse are maintained by individual researchers or small groups \citep{grassl2026bounds,brouwer2026tables,coveringrepository2026covering,colbourn2026covering,specht2026packomania,sedoglavic2026collection,comellas2026table,packebusch2016low,dobbelaere2026smallest,radziszowskismall}. Several of them changed rapidly in 2026. A quarter of the Covering Repository changed between March and November 2026, mostly through classical local search \citep{vanstaden2026local}, and the covering-array, packing and degree-diameter tables received many submissions in the same period. This activity makes a dated and verified snapshot valuable, and it makes any single snapshot transient.

\textbf{Systematic evaluation on open problems.} In 2026, generic language models with minimal tools resolved 147 of 492 open conjectures from the OEIS, formalised in Lean, with a fixed compute budget per attempt \citep{adamczewski2026oeis}. Frontier models proposed proofs or counterexamples for many of a random sample of 200 conjectures from recent arXiv papers, checked by another model rather than by experts \citep{jenne2026beyond}. Benchmarks of open problems have also appeared \citep{li2026openproblembench,zhang2026endless}. In one of them, no evaluated system yet surpasses a published frontier on parameterised construction families \citep{zhang2026endless}. In the record tables themselves, LLM-guided evolutionary search improved 22 entries of the binary linear-code tables \citep{seddas2026evolving}, and one coding agent improved thirteen bounds for edit-distance codes in five weeks \citep{yeung2026coding}. Public repositories report further records found with agents in the code, covering-code, covering-array and degree-diameter tables \citep{sanchez2026code,sitjar2026covering,marosi2026coldcase}, and agents in a shared environment found new constructions for five of twelve AlphaEvolve problems \citep{chung2026autonomous}. OEIS Open also runs generic agents, reports computational costs and compares models \citep{adamczewski2026oeis}, and OpenConjecture also samples problems at random \citep{jenne2026beyond}.

\textbf{Verifying discovered constructions.} Projects that use AI to find constructions check them in different ways. Program-search systems score every candidate with an evaluation program written for the problem, so a reported result is as reliable as that program \citep{romeraparedes2024mathematical,novikov2025alphaevolve,georgiev2025mathematical}. Work on proofs checks results in Lean, which offers a small trusted kernel but needs formal definitions and is used mainly for theorems \citep{hubert2026olympiad,tsoukalas2026advancing,anthropic2026formalizing}. The record tables themselves rest on exact computation by program, such as minimum distances computed with the computer algebra system Magma, and on the checks of their maintainers \citep{bosma1997magma,grassl2006searching}. Several Erd\H{o}s problems reported as solved already had solutions in the literature \citep{bloom2026erdos}, so a correct result must also be checked for novelty. Section~\ref{sec:4} combines these elements, with exact checks by two verifiers per table, tests against each table's own values, third-party libraries and a dated comparison with the newest known values.

\textbf{\textit{Our work differs from these in four ways.}}

\begin{itemize}
  \item First, we sample entries at random from public tables, where a program can check every candidate exactly against the newest known value, and a tie counts as a failure.
  \item Second, we measure how much attention each entry has received separately from how much room it has to improve, and we fix our predictions before the runs.
  \item Third, we compare model generations and a classical search method on the same entries.
  \item Fourth, we test why the agents succeed or fail by changing one condition at a time.
\end{itemize}

Table~\ref{tab:1} compares our design with the closest studies.

\begin{table}[htbp]
  \centering\small
  \caption{\textbf{Design features of this work and of the closest studies of AI on mathematical problems.}}
  \label{tab:1}
  {\footnotesize
\setlength{\tabcolsep}{3pt}
\begin{tabularx}{\linewidth}{@{}>{\raggedright\arraybackslash\hsize=1.18\hsize}Xllllllll>{\raggedright\arraybackslash\hsize=0.82\hsize}X@{}}
\toprule\addlinespace[3pt]
\textbf{Study} & \textbf{\begin{tabular}[b]{@{}l@{}}Year\end{tabular}} & \textbf{\begin{tabular}[b]{@{}l@{}}Public\\system\end{tabular}} & \textbf{\begin{tabular}[b]{@{}l@{}}Random\\sampling\end{tabular}} & \textbf{\begin{tabular}[b]{@{}l@{}}Exact\\checks\end{tabular}} & \textbf{\begin{tabular}[b]{@{}l@{}}Failures\\reported\end{tabular}} & \textbf{\begin{tabular}[b]{@{}l@{}}Predictions\\fixed\end{tabular}} & \textbf{\begin{tabular}[b]{@{}l@{}}Causes\\tested\end{tabular}} & \textbf{\begin{tabular}[b]{@{}l@{}}Baselines\end{tabular}} & \textbf{Scale} \\
\addlinespace[3pt]\midrule\addlinespace[3pt]
FunSearch \citep{romeraparedes2024mathematical} & 2024 & -- & -- & Yes & -- & -- & -- & -- & A few problems \\
\addlinespace[3.5pt]
AlphaEvolve \citep{novikov2025alphaevolve} & 2025 & -- & -- & Yes & Partly & -- & -- & -- & Over 50 problems \\
\addlinespace[3.5pt]
Georgiev et al. \citep{georgiev2025mathematical} & 2025 & -- & -- & Yes & Partly & -- & -- & -- & 67 problems \\
\addlinespace[3.5pt]
LLM-guided code search \citep{seddas2026evolving} & 2026 & -- & -- & Yes & -- & -- & -- & -- & One table \\
\addlinespace[3.5pt]
OEIS Open \citep{adamczewski2026oeis} & 2026 & Yes & Partly & Yes & Yes & -- & Yes & Partly & 492 conjectures \\
\addlinespace[3.5pt]
OpenConjecture \citep{jenne2026beyond} & 2026 & Yes & Yes & -- & Yes & -- & -- & -- & 200 conjectures \\
\addlinespace[3.5pt]
AlphaProof Nexus \citep{tsoukalas2026advancing} & 2026 & -- & Partly & Yes & Yes & -- & Partly & Partly & 353 Erd\H{o}s problems, 492 conjectures \\
\addlinespace[3.5pt]
OpenAI release \citep{openai2026mathematical} & 2026 & -- & -- & Partly & Partly & -- & -- & -- & 722 manuscripts \\
\addlinespace[3.5pt]
\textbf{This work} &  & \textbf{Yes} & \textbf{Yes} & \textbf{Yes} & \textbf{Yes} & \textbf{Yes} & \textbf{Yes} & \textbf{Yes} & \textbf{13 tables, 9 areas, 2,593 runs} \\
\addlinespace[3pt]
\bottomrule\end{tabularx}

\vspace{3pt}{\raggedright A dash (--) marks a feature the study does not have.\par}
}
\end{table}

\section{Methodology}
\label{sec:3}

This section describes how the audit was designed and run. Section~\ref{sec:3.1} covers the tables and their open entries, Section~\ref{sec:3.2} the neglect scores, cores and sampling, Section~\ref{sec:3.3} the agents and compute budgets, and Section~\ref{sec:3.4} the advance commitments and statistics. Section~\ref{sec:4} describes how each record was verified and compared with the newest known values.

\begin{figure}[htbp]
  \centering
  \includegraphics[width=\linewidth]{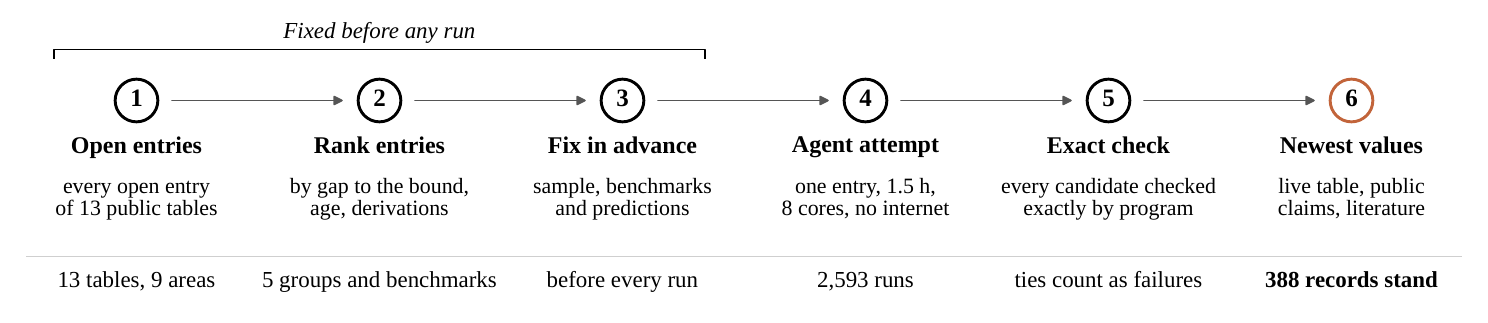}
  \caption{\textbf{The common procedure applied to every table.}}
  \label{fig:2}
\end{figure}

Every experiment follows the procedure in Figure~\ref{fig:2}. Before any run of a table, we fixed its open entries, their neglect scores (Section~\ref{sec:3.2}), its classic benchmarks where a rule could define them, the sample and a predicted probability of success for each sampled entry. One agent then attempted one entry under a fixed limit on wall-clock time, CPU cores and model usage (Section~\ref{sec:3.3}), and every candidate had to pass an exact check by program and beat the newest known value (Section~\ref{sec:4}). Appendix~\ref{app:A} lists how the procedure differs between tables and reconciles the counts from the open entries to the standing records. Table~\ref{tab:2} defines the terms we use throughout the paper.

\begin{table}[htbp]
  \centering\small
  \caption{\textbf{Terms used throughout the paper.}}
  \label{tab:2}
  {\setlength{\tabcolsep}{4pt}
\begin{tabularx}{\linewidth}{@{}l>{\raggedright\arraybackslash}X@{}}
\toprule\addlinespace[3pt]
\textbf{Term} & \textbf{Meaning} \\
\addlinespace[3pt]\midrule\addlinespace[3pt]
Open entry & An entry whose best known value is worse than its proven bound or, where no useful bound exists, is not known to be optimal. \\
\addlinespace[3.5pt]
Record & A verified candidate that beats the newest known value. A tie is a failure. \\
\addlinespace[3.5pt]
Standing record & A record that no one had matched or beaten by 10 December 2026. All record counts in the paper are standing records. \\
\addlinespace[3.5pt]
Success & A verified candidate that beats the value given to the agent. A successful run produced one. \\
\addlinespace[3.5pt]
Neglect score & A score computed from the table alone before any run. It is higher when a value looks weak and has drawn little attention. \\
\addlinespace[3.5pt]
Attention group, Q1 to Q5 & Fifths of the neglect score within each table (within each field for linear codes), from Q1, most attended, to Q5, least attended. \\
\addlinespace[3.5pt]
Core & The classic benchmarks of a table, chosen by a fixed rule before any run, in five tables. Q1 entries are not counted among them. \\
\addlinespace[3.5pt]
Compute budget & The wall-clock time, CPU cores and model-usage limit of one run. Main runs had 1.5 hours and eight cores. Other limits are multiples of the main one. \\
\addlinespace[3.5pt]
Agent and model & An agent is a coding tool with its model, Claude Code with Opus 5.5 or Codex with GPT-6.1 Sol. The model is the language model itself. \\
\addlinespace[3pt]
\bottomrule\end{tabularx}
}
\end{table}

\subsection{Tables and open entries}
\label{sec:3.1}

We chose thirteen tables in nine areas of mathematics that publish best-known values with dated sources and whose candidates a program can check exactly, and whose records were obtained in different ways, including recent AI-assisted search in matrix multiplication and the AlphaEvolve problem set \citep{novikov2025alphaevolve,googledeepmind2026alphaevolve}. We added tables up to the cutoff date of 15 November 2026. Sampling is random within tables but not across them, so our results describe these thirteen tables rather than best-known constructions in general. Table~\ref{tab:3} lists the thirteen tables, from their open entries to the runs and new records. The New records column gives the number of new records that the agents set during the experiments. It counts only records that no one had matched or beaten (Section~\ref{sec:4.1}). Appendix~\ref{app:B} gives more detail on each table.

\begin{table}[htbp]
  \centering\small
  \caption{\textbf{The thirteen tables, from open entries to runs and new records.}}
  \label{tab:3}
  {\setlength{\tabcolsep}{4pt}
\begin{tabular*}{\linewidth}{@{\extracolsep{\fill}}lllllll@{}}
\toprule\addlinespace[3pt]
\textbf{Index} & \textbf{Name} & \textbf{Area} & \textbf{Open entries} & \textbf{Checkable entries} & \textbf{Runs} & \textbf{New records} \\
\addlinespace[3pt]\midrule\addlinespace[3pt]
1 & Linear codes & Coding theory & 106,509 & 28,456 & 1,633 & 323 \\ \addlinespace[2.5pt]
2 & Constant-weight codes & Coding theory & 758 & 729 & 160 & 16 \\ \addlinespace[2.5pt]
3 & Unrestricted codes & Coding theory & 80 & all & 69 & 6 \\ \addlinespace[2.5pt]
4 & Qubit stabilizer codes & Quantum coding & 384 & all & 79 & 10 \\ \addlinespace[2.5pt]
5 & Weight-6 quantum LDPC & Quantum coding & no table & 1 target & 194 & 0 \\ \addlinespace[2.5pt]
6 & Covering designs & Combinatorial design & 9,490 & all & 110 & 22 \\ \addlinespace[2.5pt]
7 & Covering arrays & Combinatorial design & 561 & all & 40 & 9 \\ \addlinespace[2.5pt]
8 & Degree-diameter graphs & Graph theory & 155 & all & 43 & 1 \\ \addlinespace[2.5pt]
9 & Matrix-multiplication ranks & Algebraic complexity & 179 & all & 46 & 1 \\ \addlinespace[2.5pt]
10 & Sorting networks & Algorithms & 51 & all & 43 & 0 \\ \addlinespace[2.5pt]
11 & AlphaEvolve problem set & Analysis and geometry & 16 & all & 16 & 0 \\ \addlinespace[2.5pt]
12 & Circle packings & Discrete geometry & 361 & all & 48 & 0 \\ \addlinespace[2.5pt]
13 & Low-autocorrelation sequences & Sequence design & 224 & all & 48 & 0 \\ \addlinespace[2.5pt]
\midrule\addlinespace[3pt]
 & \textbf{Total} & & \textbf{118,768} & & \textbf{2,529} & \textbf{388} \\ \addlinespace[3pt]
\bottomrule\end{tabular*}
}
\end{table}

In tables with a proven bound, an entry is open if its best known value is strictly worse than that bound. Where the proven bounds lie far from the records, as for circle packings, matrix-multiplication ranks and the AlphaEvolve problems, every listed entry not known to be optimal is open. The two code tables are far larger than the others, so we narrowed them in two steps (Table~\ref{tab:3}). We kept only entries whose candidates a program can check exactly within about ten minutes, and we removed 165 linear-code entries whose listed value was already out of date, because a better value had been published elsewhere or our own trial runs before this work had already improved it. We call the remaining entries the checkable entries, and every success rate we report for these tables, the share of entries that the agents improved, refers to them.

Two tables need extra care when we decide what counts as a record. The qubit stabilizer page has not been updated since May 2024, so newer values may appear only in papers. For this table, our check against public claims made after that date therefore matters more. Weight-6 quantum LDPC codes have no maintained table at all. There the target was the best figure of merit kd\textsuperscript{2}/n for n $\le$ 300 that we found in the literature, 14.22. A public leaderboard \citep{unitaryfoundation2026open} in fact listed a weight-6 code [[294,42,11]] with 17.29 from 11 November, so no quantum LDPC result is counted as a record (Section~\ref{sec:10}).

\subsection{Neglect scores, cores and sampling}
\label{sec:3.2}

For each table we computed a neglect score from the table itself, before any run. The score combines two kinds of evidence. The first is how weak a value looks, from its gap to the best proven bound relative to the size of the entry and its shortfall against neighbouring entries. The second is signs of attention that say nothing about the value itself, such as the years since the entry changed, derivation from a neighbour by a standard operation such as shortening a code, and a construction marked missing in the table. A high score can therefore mean that an entry has been neglected or that its value has room to improve. Section~\ref{sec:6.3} tests which of the two predicts success. The weights were set before each table's runs and were not tuned afterwards. Appendix~\ref{app:B} gives the definitions in full.

Within each table, and within each field for linear codes, we split entries into five equal groups, Q1 to Q5, by neglect score. Q1 holds the fifth of entries that have received the most attention, and Q5 the fifth that have received the least. We sampled at random within each group with fixed seeds. The random code sample has 240 entries, 210 linear and 30 constant-weight. It takes six entries from each combination of attention group with the seven linear-code fields and the constant-weight table, or 48 per group.

For five tables (degree-diameter graphs, matrix-multiplication ranks, sorting networks, circle packings and low-autocorrelation sequences) we also fixed, before their runs, a core of classic, heavily studied benchmark entries. Each core is defined by a rule that picks out the small classical cases that the literature of its field treats as benchmarks (Table~\ref{tab:6}). These rules select small entries, so the cores differ from other entries in size as well as in how much they have been studied. The cores comprise 50 entries, each attempted once. The 64 sessions on eight classic Ramsey lower bounds are reported separately (Section~\ref{sec:5.2}). Where no core rule was fixed in advance, as in the code tables, we compare Q1 with Q5, as specified before those runs, and do not count Q1 among the classic benchmarks.

\subsection{Agents and compute budgets}
\label{sec:3.3}

Each main run gave one agent one entry, 1.5 hours of wall-clock time, eight CPU cores, a C compiler and Python, a fixed limit on model usage and no internet access. In the first batch of random code entries, a run used on average about a fifth of that limit. The instructions stated the object, the best known value with its source and date, any bound and what counts as a record. Appendix~\ref{app:C} shows the full instructions. In five tables it also supplied the published construction as a starting point, and in degree-diameter graphs and covering designs it did so where one was published (Appendix~\ref{app:A}). In the targeted code samples the instructions also gave the code tables' description of the current record. The random code entries and the other tables received no starting construction.

The main runs used Claude Code driving Opus 5.5 at high reasoning effort and Codex driving GPT-6.1 Sol at extra-high reasoning effort, two of the strongest publicly available agents when the experiments began. Within each group of six sampled entries the two agents alternated, three entries each. Model and agent harness therefore vary together. The comparison of model generations ran eight models from the same two families on the same entries, with the same instructions, compute budget and checks (Table~\ref{tab:7}). The agents also used model inference on remote servers, whose amount we cannot observe, so the comparison with classical search in Section~\ref{sec:7.2} matches local computation and time only. Appendix~\ref{app:A} gives every count and its source. Appendix~\ref{app:C} explains how we chose the main compute budget.

\subsection{Advance commitments and statistics}
\label{sec:3.4}

Before each batch we fixed its entries, predictions and planned analyses. None of them changed afterwards, and dated records show that each was fixed before the first run of its batch. Each follow-up experiment that tested a prediction had a written protocol fixed before its runs. The repeat runs and the record attempts were exploratory.

The predictions came from three sources, each fixed before the runs it predicted. For the pilot, the prediction was the neglect score itself. For the first batch of random code entries, it was a boosted-tree model fitted on 856 earlier runs and fixed before the sample was run, so its performance on that sample is prospective. For the tables that followed, it was a logistic model of a gap score between 0 and 1 and the agent, fitted on 1,100 code-table runs. Its performance on the code tables is in sample, and the tables it had never seen give the prospective test (Section~\ref{sec:6.2}). For the second batch, it was the model chosen by the same rule, refitted on all 1,254 finished code-table runs and fixed before the sample was run.

The analyses fixed in advance were success rates with 95\% Wilson intervals, the area under the ROC curve (AUC) of the fixed predictions, the Brier score, Fisher's exact test of the core (or of Q1 where no core was fixed) against Q5, and McNemar's exact test for paired comparisons. The AUC is the probability that a randomly chosen improved entry was given a higher predicted chance than a randomly chosen unimproved one, so 0.5 is chance and 1 is perfect. We report two-sided p-values without correction for multiple comparisons. The paper reports about thirty tests. The central results remain significant after a Bonferroni correction for 32 tests, and several secondary results do not and should be read as suggestive. Appendix~\ref{app:G} lists the tests added after an internal review, every test with its p-value and the correction.

\section{Verifying new records}
\label{sec:4}

A record in this work is a claim that an explicit object beats the best value known for its entry. Such a claim can fail in four ways. The object may lack the claimed property, the verifier may check the wrong property, the value may already be known, or the construction may reproduce one that the model saw during training. This section describes how we guarded against each failure. Section~\ref{sec:4.1} follows candidates from the runs to the standing records. Sections~\ref{sec:4.2} to \ref{sec:4.4} describe the checks against wrong definitions, coding errors and earlier results, and Section~\ref{sec:4.5} explains why we relied on exact computation rather than formal proof. Appendix~\ref{app:D} gives the details.

\subsection{From candidate to standing record}
\label{sec:4.1}

\begin{figure}[htbp]
  \centering
  \includegraphics[width=0.7\linewidth]{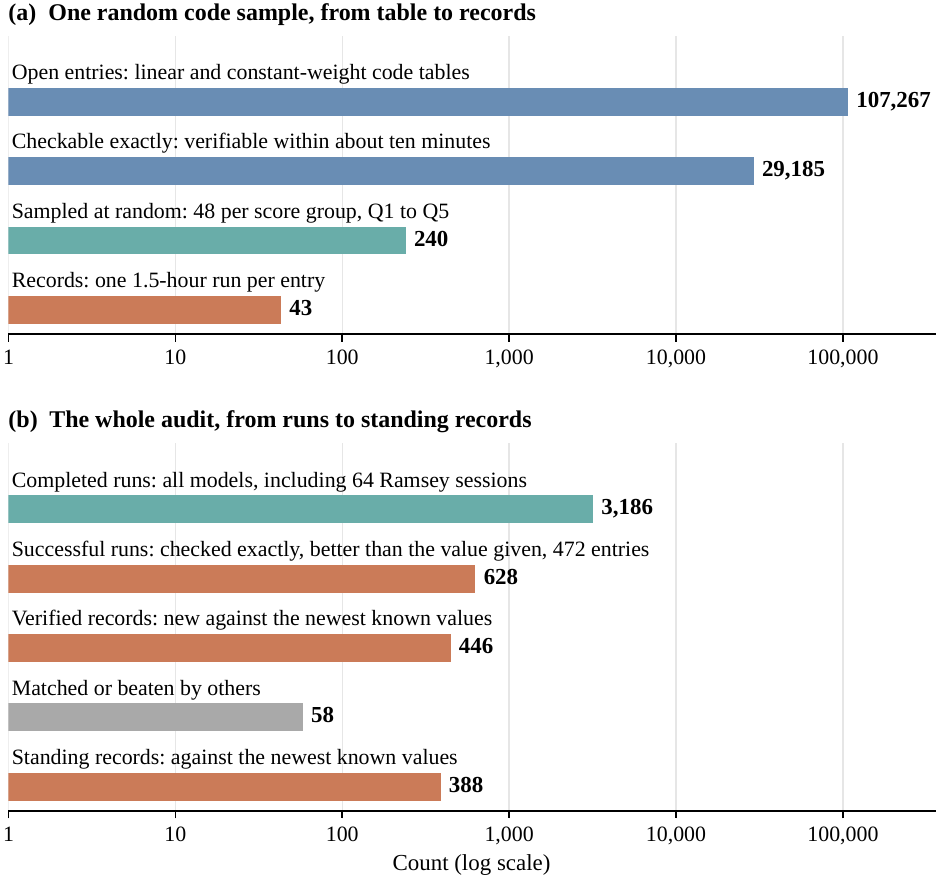}
  \caption{\textbf{From completed runs to standing records.} (a) One random code sample. (b) Runs of the main experiment, the repeat runs, the same-total-time runs and a 20-run pilot. The first two stages count runs and the last three count records. The grey bar shows the records that others matched or beat, which are not counted.}
  \label{fig:3}
\end{figure}

Every record in this work is an explicit object, such as a code, a graph, a sorting network or a multiplication scheme. Checking it is a finite, exact computation, for example of a minimum distance or a diameter. A candidate became a record only after three steps (Figure~\ref{fig:3}). First, two separately written exact checks (Section~\ref{sec:4.3}) had to accept it as valid and as strictly better than the value stated in the agent's instructions. Second, it had to beat every value we could find in the newest copy of its table, in public repositories, on a public leaderboard and in recent arXiv papers (Section~\ref{sec:4.4}). Third, it had to beat all of these again when we repeated the comparison on 10 December 2026.

In the continuous tables, a candidate counted as a record only if it beat the published value by more than one part in 10\textsuperscript{10}, a margin fixed before the runs. The three circle-packing improvements raised the radius by only 2 to 3 parts per billion, which is consistent with numerical refinement of the published configurations. We judged this after the runs, report these improvements separately as polishing and do not count them as records.

Each step removed candidates. Some verified candidates were not new. A value on an AlphaEvolve constant had already been surpassed by results posted in October 2026 (Appendix~\ref{app:E}), and a quantum LDPC code that beat the best figure of merit we found in the literature did not beat a code on a public leaderboard (Section~\ref{sec:10}). Others had matched or beaten 58 of our 446 verified records, and we count only the other 388. We count only records that beat every known value on the date of the comparison. This rule is conservative, since some of the records that others matched may predate the competing claims. Some of the 388 records follow from others. Standard operations on codes, such as shortening, puncturing and extension, derive 47 of them from another of our records, 46 linear codes and one qubit code. We still count these records, because each improves an entry of its table, and 341 records do not follow from any other record of ours. Of the 58 losses, 47 came from four tables that other groups are revising actively: covering designs, covering arrays, constant-weight codes and unrestricted codes. The other 11 were linear codes that recent public claims matched. No one matched or beat the 10 qubit stabilizer records, the matrix-multiplication rank or the degree-diameter graph. \textbf{For anyone who uses agents to find new results, this is a practical lesson of the audit}. A verified improvement is not yet a record, and in a table under active revision a record can be lost within weeks.

\subsection{Getting the definitions right}
\label{sec:4.2}

Checking an object is the easier part of verification. The larger risk is a verifier that computes correctly but checks the wrong property, for example over the wrong field, with a different definition of diameter or coverage, with an off-by-one error in the record threshold or with a table convention that we missed. A second verifier does little against this risk, because two programs that read a definition in the same mistaken way agree on the same mistaken answer.

We therefore tested every verifier against the tables themselves. The verifiers recomputed 14,893 published or claimed objects across the thirteen tables, among them 922 codes from codetables.de, 9,523 covering designs, 2,766 matrix-multiplication schemes and 355 circle packings from Packomania. A verifier that applied the wrong definition or convention would disagree with many of these values. Every value that the verifiers finished computing agreed with the published one, apart from seven cases. On inspection, none of these reflected a wrong definition or a wrong computation. Five traced to faulty inputs, such as a truncated archive or a construction whose description gives only a lower bound. The other two were covering arrays larger than one verifier accepts, and the second verifier confirmed them. Sixteen codes were not decided within the one-hour limit for the minimum distance. Fifty-one sorting networks on 42 to 64 inputs exceeded the verifiers' input limit, and no record has more than 40 inputs. Reproducing a table's own values at this scale is the most direct evidence that a verifier applies that table's definition.

\subsection{Independent verifiers, mutation tests and third-party libraries}
\label{sec:4.3}

Each table had two verifiers, written separately with the help of an AI coding agent and using different algorithms or data representations (Table~\ref{tab:8}). For linear codes, for example, two separate programs computed the exact minimum distance, and sorting networks were checked on every input of zeros and ones, once in Python and once in C. The agents could call the first verifier during their runs, and the second was used only for the final check. A candidate counted only if two separately written exact checks accepted it. For 288 candidates, 285 linear codes and 3 qubit codes, the second verifier reached its time limit, and the programs written separately for the re-checks supplied the second check. Because both verifiers were written with the help of AI agents, their errors may be correlated. We therefore validated each pair on positive controls, in which the published record must pass as valid but not as an improvement, and on negative controls, in which corrupted candidates must fail. The two verifiers had to agree on every control.

Mutation tests extend the negative controls to every verifier at scale. We corrupted candidates automatically, for example by changing one symbol, removing an edge, perturbing a coefficient, placing a value exactly at the record threshold or corrupting the input format, and required every verifier to reject every corrupted candidate. About 21,500 corrupted candidates went through the verifiers that decide records, and none was accepted. Every construction behind the records was also checked again by programs written separately for that purpose, and all passed.

Finally, we re-checked the records with programs built on widely used third-party libraries, so that a mistake shared by our own programs could not decide a record. For the records of Section~\ref{sec:10}, igraph and networkx confirmed the degree and diameter of the large graphs, python-flint and SymPy confirmed the multiplication schemes in exact rational arithmetic, and dist-m4ri certified the distance of the quantum LDPC code (Table~\ref{tab:8}). The library checks covered 434 records, including every record counted here, and none disagreed. Libraries proved 336 of them exactly. GAP with its coding-theory package GUAVA checked 246 of the 334 linear codes and the constant-weight and unrestricted codes, SageMath the covering designs and covering arrays, networkx and igraph the graph, and python-flint the multiplication scheme (Table~\ref{tab:8}). For the other 88 linear codes, over fields of 4 to 9 elements, an exact search is out of reach. For these and for the 10 qubit stabilizer codes, the randomized distance search QDistRnd found the claimed distance but cannot exclude a lower one. For these 98 records, the exact distance rests on our two verifiers.

\subsection{Novelty audit and contamination}
\label{sec:4.4}

We compared each verified candidate with the newest copy of its table, with claims in 216 GitHub repositories and on a public leaderboard of 3,889 quantum codes, and with 159 arXiv papers posted since the table's last change. A candidate that ties or trails any of these is not counted, so a value matched by an earlier independent claim is credited to that claim. The code tables already include every value that shortening, puncturing and extension give from their listed codes. We applied the same operations to the public claims, and none implied a value as good as one of our records. Before sampling, we had also removed from the list of open entries 2,038 code-table entries whose listed values recent public claims or our own trial runs had already raised (Section~\ref{sec:3.1}). We did not search journals that arXiv does not index. No maintained table of degree-diameter graphs was reachable on that date, so the two degree-diameter records were compared only with public repositories and papers.

Because the models were trained on public text, a record could in principle reproduce a construction that a model had seen. The agents had no internet access during the runs, so such a construction could come only from recall, not from a search of the web. A construction reproduced from any of the sources above would at best tie, and so would not count. Two further observations argue against recall. On linear codes, Opus 5.5 and GPT-6.1 Sol improved entries near a recent public claim less often than other entries (19\% against 31\%, p = 0.005), the opposite of what recall would produce, although such entries may also differ in difficulty. Nor do the agents' notes suggest recall. Phrases such as "from memory" appear in none of the notes from record runs. These checks cannot exclude constructions from sources we did not search, such as older papers whose results the tables never recorded (Appendix~\ref{app:F}).

\subsection{Exact computation rather than formal proof}
\label{sec:4.5}

Each of our claims states that an explicit finite object has a property, for example that a linear code of length 246 and dimension 17 has minimum distance at least 109. A proof assistant such as Lean can state such a claim, but a direct proof would then carry out the computation inside the proof checker, which was out of reach at the sizes of our records. Certificates, such as certified SAT proofs, could lower this cost, but we did not build them. The Lean kernel evaluates by symbolic reduction, far more slowly than compiled code. It needed 4 minutes and 21.7 GB of memory to check the 2$\times$7$\times$9 scheme of Section~\ref{sec:10}, about 1.6 million products of coefficients, whereas the largest ternary code requires comparing about 218 million pairs of codewords, and a direct check of a sorting network on n inputs runs all 2\textsuperscript{n} inputs of zeros and ones. The usual shortcut is Lean's \texttt{native\_decide} command, which runs the computation as compiled machine code outside the small trusted kernel and accepts its result. A proof that uses it gives about the same assurance as a checked program. A formal proof also leaves the definition risk of Section~\ref{sec:4.2} in place, because a wrongly formalised definition still passes. For tables of best-known constructions, the established practice is exact computation by program. The linear-code tables, for example, compute minimum distances with the computer algebra system Magma \citep{bosma1997magma,grassl2006searching}, and the constant-weight and covering-design tables were built from constructions found and checked by computer \citep{brouwer1990new,gordon1995new}.

Where the computation is small, a formal check is feasible, and we carried one out. The Lean 4 kernel proves, without \texttt{native\_decide}, that the rank-98 scheme for 2$\times$7$\times$9 matrix multiplication (Section~\ref{sec:10}) satisfies all 15,876 Brent equations, the polynomial identities that define a valid scheme (Appendix~\ref{app:D}).

\section{Attempts at open entries}
\label{sec:5}

This section reports how many open entries the agents improved, and which ones. Each attempt is one agent session with a 90-minute time limit. With one session per entry, the agents improved 17\% of 480 randomly chosen open entries of the code tables, half of the successful runs reached their record within 15 minutes, and this work \textbf{produced 388 new standing records} (Section~\ref{sec:5.1}). The agents improved 34\% of the least-attended entries but only 10\% of the most-attended ones, and the gap holds across tables and within them. They improved none of the 50 classic benchmarks, even when further sessions went to the ten judged most likely to yield (Section~\ref{sec:5.2}). The two covering tables are the exception, with high rates in every attention group. Classical local search is revising both tables rapidly. A quarter of the Covering Repository changed between March and November 2026, and others matched or beat 24 of our 55 covering records within weeks, so the tables' own evidence does not yet show which values are strong (Section~\ref{sec:5.3}). Without them, the agents improved only 2\% of the most-attended entries.

\subsection{Records on randomly chosen entries}
\label{sec:5.1}

On 480 open entries of the code tables, drawn at random from all five attention groups, the agents improved 81 (17\% $\pm$ 3\%, 95\% interval) within 1.5 hours each. Because the sample gives each field, code family and attention group equal weight, 17\% is the yield in this sample, not a share of all open entries. We drew the entries in two batches of 240 by the same rule, and the two batches gave similar rates (18\% and 16\%, Fisher's exact test p = 0.63).

These rates give the yield of one session per entry at this compute budget. They do not give the share of entries that can be improved. In repeat runs, 50 entries of the random sample were each attempted twice more at 1.5 hours, once by each agent. Of these 100 runs, 26 set a record. Of the 50 entries, 17 improved in at least one of the two runs and only 9 in both, so a second attempt adds substantially. With one session per entry, about 4,500 out of the 29,185 open entries of the linear and constant-weight code tables that can be checked exactly would improve (Appendix~\ref{app:H}). This estimate comes from a boosted model of the same form as the predictions fixed in advance (Section~\ref{sec:6.1}), refitted on all 1,254 finished code-table runs.

\begin{figure}[htbp]
  \centering
  \includegraphics[width=0.6\linewidth]{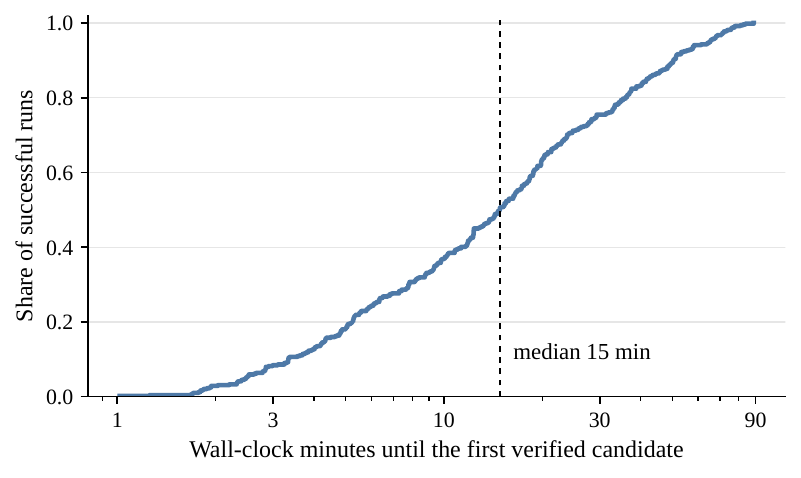}
  \caption{\textbf{Time from the start of a successful run to its first verified candidate that beat the value in its instructions, on a log scale.} Cumulative distribution over the 489 successful runs of Opus 5.5 and GPT-6.1 Sol completed before 15 November 2026. The dashed line marks the median.}
  \label{fig:4}
\end{figure}

Successful runs are fast. In the runs completed before 15 November 2026, the current models, Opus 5.5 and GPT-6.1 Sol, made 489 successful runs on 450 distinct entries (Appendix~\ref{app:A}). The median run reached its record after 15 minutes, and nine in ten records came within 51 minutes (Figure~\ref{fig:4}).

Across all runs, the standing records comprise 323 linear codes, 16 constant-weight codes, 22 covering designs, 9 covering arrays, 6 unrestricted codes, 10 qubit stabilizer codes, one degree-diameter graph and one matrix-multiplication rank. Others had matched or beaten 58 further records of this work, and we do not count them (Section~\ref{sec:11}). Most improvements are small. Almost all raise a code's distance or size by one unit or remove one block or row. The largest relative improvements occur in the constant-weight, covering and unrestricted tables, for example a ternary code of length 16 and minimum distance 5 with 20,898 codewords, where the best known had 19,683 (Appendix~\ref{app:E}). In these tables the value counts codewords or blocks, and a listed value can come from a general construction. The 19,683 codewords, for example, are 3\textsuperscript{9}, the size of a linear code, and a nonlinear code can exceed such a value by many words at once.

\subsection{Records by attention group}
\label{sec:5.2}

The neglect score combines the weakness of a value with signs of past attention (Section~\ref{sec:3.2}). The contrasts below therefore show which entries the agents improve, and Section~\ref{sec:6.3} tests which part of the score carries the effect.

\textbf{Across tables.} Eleven tables have entries attempted in both Q1 and Q5. Across them, the agents improved 15 of 145 Q1 entries (10\%), against 49 of 145 Q5 entries (34\%), a difference of 23 $\pm$ 9 percentage points (95\% interval). Stratified by table, the Mantel-Haenszel odds ratio is 5.7 (exact stratified p = 2 $\times$ 10\textsuperscript{-7}), and the contrast survives the removal of any single table (Appendix~\ref{app:H}). Without the two covering tables, which do not follow the pattern for reasons we examine in Section~\ref{sec:5.3}, the agents improved 3 of 121 Q1 entries against 36 of 121 Q5 entries (odds ratio 18.6). Twelve of the 15 Q1 records thus come from the covering tables, where the score does not separate weak values from strong ones (Section~\ref{sec:5.3}). Appendix~\ref{app:B} gives the rate in every group of every table.

\begin{figure}[htbp]
  \centering
  \includegraphics[width=0.7\linewidth]{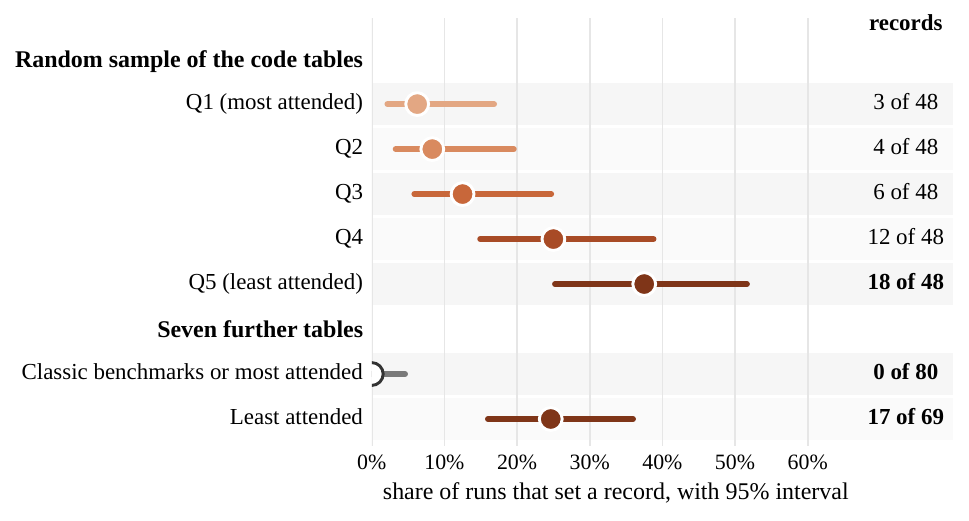}
  \caption{\textbf{Share of runs that set a record, by attention group.} Upper block, 240 random code entries (48 per group). Lower block, the classic benchmarks of five tables pooled with the Q1 entries of the unrestricted and qubit code tables, against Q5 in the same seven tables. Bars show 95\% intervals.}
  \label{fig:5}
\end{figure}

\textbf{Within the code tables.} In the first random code sample, records rose steadily from 3 of 48 entries in Q1 to 4, 6, 12 and 18 of 48 in Q2 to Q5 (6\% to 38\%, Cochran-Armitage trend p = 6 $\times$ 10\textsuperscript{-6}, Figure~\ref{fig:5}). The most-attended group is therefore not immune, and we do not count it among the classic benchmarks. The unrestricted and qubit stabilizer code tables showed the same pattern more sharply. The agents improved no Q1 entry in either, against 5 of 13 Q5 entries for unrestricted codes (p = 0.016) and 9 of 16 for qubit stabilizer codes (p = 0.0008).

\textbf{Classic benchmarks. In the five tables with explicit cores,} none of the 50 core entries was improved at the main compute budget (two-sided 95\% upper bound 7\%). They include 3$\times$3$\times$3 and 4$\times$4$\times$4 matrix multiplication, the smallest open sorting networks and circle packings of up to 50 circles. In the same tables, they improved 3 of 40 Q5 entries (8\%, p = 0.08). This agrees with the code tables but does not decide the question alone. With five times the time, an agent improved one core entry, a degree-diameter record unchanged since 1998 (Sections~\ref{sec:7.3} and \ref{sec:10}).

\textbf{Focused attempts on the cores.} To test whether the cores held only because each had one session, we gave them further sessions under a rule fixed before these runs. The rule set aside the eight packings, where only numerical refinement is possible, and the rank of 2$\times$3$\times$3 matrix multiplication, which is proven optimal. It ranked the other 30 cores outside the longer-run test by the transfer prediction (Section~\ref{sec:6.2}), with at most four from any table. The ten highest received twelve further 90-minute sessions each, thirteen in all. They were four low-autocorrelation sequences, three matrix-multiplication formats, two degree-diameter graphs and the depth of sorting networks on 22 inputs. The other 28 cores outside the longer-run test, except 2$\times$3$\times$3, received one further attempt each. None of the 148 new attempts set a record. Over the 130 attempts on the ten focus cores, the probability of success per attempt is therefore below 2.3\% (exact one-sided 95\% bound).

\textbf{The cores are not the lowest-score groups.} Of the 22 core entries that were also drawn in the random sample of their tables, only 2 had been placed in Q1. The neglect score therefore does not identify the entries that the field regards as classic benchmarks, and cores held even where the score ranked them as neglected. For this reason our tests do not pool cores with Q1 groups. Pooled as in Figure~\ref{fig:5}, they give 0 of 80 against 17 of 69, with the sequence entry of length 73 in both groups, but 14 of the 17 records come from the two further code tables.

\textbf{Ramsey bounds. Eight classic Ramsey lower bounds,} chosen rather than sampled, all held in 64 sessions of four hours each. We report them separately because their selection and compute budget differ from those of the main experiment.

\subsection{Covering tables}
\label{sec:5.3}

\textbf{The exception.} In the two covering tables, the agents' records among the most-attended entries do not show progress on well-studied problems. In covering designs, a standard local search with the same budget improved these entries almost as often, and the agents pulled far ahead only in the less-attended entries. We did not run this test on covering arrays. Both tables were improved at high rates in every attention group, which the neglect score did not predict. In particular, covering arrays were improved in 19 of 40 runs against the live table, 5 of 8 in Q1 and 5 of 8 in Q5. Covering designs were improved in 7, 7, 7, 3 and 8 of the 16 runs in Q1 to Q5, scored against the newest values. Classical local search is revising both tables rapidly. A quarter of the Covering Repository changed between March and November 2026, and others matched or beat 24 of our 55 covering records, against 11 of our 334 linear-code records.

\textbf{Testing the explanation.} We designed two checks after seeing the results. First, among runs that started from the current value, entries revised between March and November were improved about as often as the rest (7 of 15 against 25 of 58), so recent revision alone does not mark the weak values. Second, we ran a standard weighted local search \citep{vanstaden2026local} on the same 80 covering-design entries, with the same starting covers and the same compute as the agents. It improved 13 entries, against 32 for the agents. In Q1 it improved 6 of 16, close to the agents' 7. In the other groups it improved 7 of 64, against the agents' 25. Without a starting cover it reached no valid cover of the listed size, while the agents improved 7 of these 15 entries.

\textbf{What follows.} Many of the most-attended covering-design values, and plausibly covering-array values, are weak in a way that the neglect score, computed from the table alone, cannot see. The high Q1 rate in these tables therefore reflects these weak values. In Q2 to Q5, where the local search rarely succeeded, the agents improved 25 of 64 entries.

\section{Predicting which entries improve}
\label{sec:6}

This section asks how well records can be predicted before any run, and which evidence carries the prediction. Predictions fixed in advance ranked outcomes on 480 randomly chosen code entries with AUC 0.83, and their totals were close to the observed ones (Section~\ref{sec:6.1}). A two-input model, applied unchanged, ranked outcomes well in five of the eight unseen tables where it could be evaluated (pooled AUC 0.80 there, 0.61 over all ten unseen tables), and it failed in the two covering tables and the low-autocorrelation sequences (Section~\ref{sec:6.2}). The prediction rests on how weak a value is against its proven bound and its neighbours. Signs of attention that say nothing about the value add no detectable information once the gap is known (Section~\ref{sec:6.3}). We therefore read the gradient of Section~\ref{sec:5.2} as showing where values look weak by their table's own evidence. The data do not show that attention decides which entries the agents improve.

\subsection{Predictions on randomly chosen entries}
\label{sec:6.1}

Every prediction was fixed before the runs it predicted (Section~\ref{sec:3.4}). For the first random code sample, we fixed a boosted-tree model fitted on 856 earlier code-table runs, none of them on entries of the sample. Its inputs included the agent, the field and table, the length and rate of the code, the gap to the bound, the neglect score and its components, and the estimated computational cost of verification. On the 240 sampled entries, with 43 successes, it reached AUC 0.83 (95\% interval 0.76 to 0.89).

For the tables that followed, we fixed a simpler logistic model with two inputs available in every table, a gap score between 0 and 1 and the agent. In the later tables the gap score is the within-table percentile of the gap to the best bound. We fitted this model on code-table runs that include the first batch, so its AUC there, 0.76, is in sample. Almost all of it comes from the gap term.

\textbf{A second batch.} To test whether this result depends on one batch, we drew 240 further code-table entries by the same rule with a new seed. The draw excluded all 1,854 entries attempted or set aside in earlier experiments, and we fixed its predictions before any of its runs. The same selection rule, applied to models refitted on all 1,254 finished code-table runs, again chose a boosted-tree model. On the 240 entries, with 38 successes, it reached AUC 0.84 (0.78 to 0.90), and the logistic model reached 0.77. Over all 480 entries (81 successes), the predictions fixed in advance give AUC 0.83 (0.79 to 0.87). The two batches were scored by models fitted at different times, so we also give the value for each batch. As fixed in advance, both models beat a constant prediction in Brier score in each batch, and over all 480 entries the boosted tree scored 0.111 and the logistic model 0.120, against 0.155 for a constant prediction equal to the success rate of earlier runs, fixed in advance. The gradient across attention groups was clear in each batch (Cochran-Armitage trend p = 6 $\times$ 10\textsuperscript{-6} and 0.004), although in the second batch it was not monotone at the most-attended end.

\begin{figure}[htbp]
  \centering
  \includegraphics[width=0.6\linewidth]{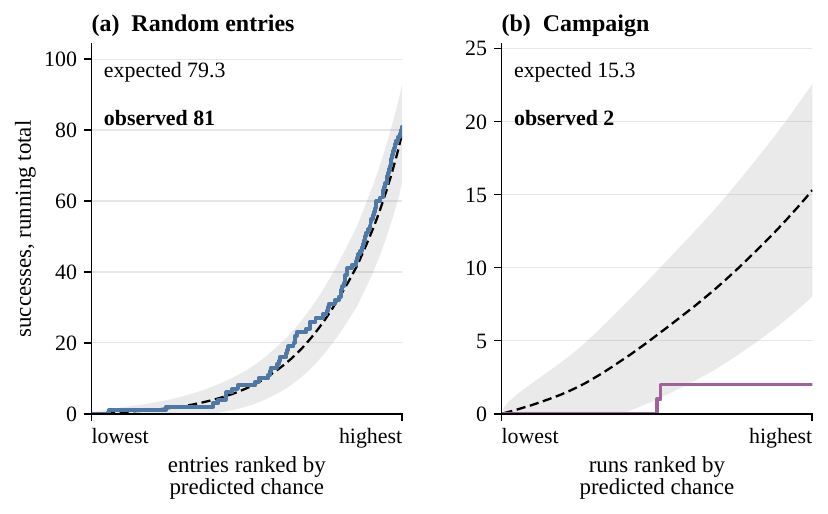}
  \caption{\textbf{Expected and observed successes, with entries ranked by the prediction fixed in advance.} Dashed lines are expected totals, steps are observed totals and grey bands show the range expected by chance. (a) The 480 random code entries. (b) The 176 runs of the campaign (Section~\ref{sec:9}).}
  \label{fig:6}
\end{figure}

The totals were also close to the predictions. Over all 480 entries, the agents set 81 records against 79.3 expected, within the range expected by chance (Figure~\ref{fig:6}). On the classic benchmarks and most-attended entries of the campaign of Section~\ref{sec:9}, the same kind of estimate expected 15.3 successful runs, and 2 occurred. We could therefore estimate in advance both which entries were likely to improve and about how many records a batch would yield. A shortfall against the estimate, as on the classic benchmarks, marks entries that resist more than their tables suggest.

\subsection{Predictions on new tables}
\label{sec:6.2}

\begin{figure}[htbp]
  \centering
  \includegraphics[width=0.65\linewidth]{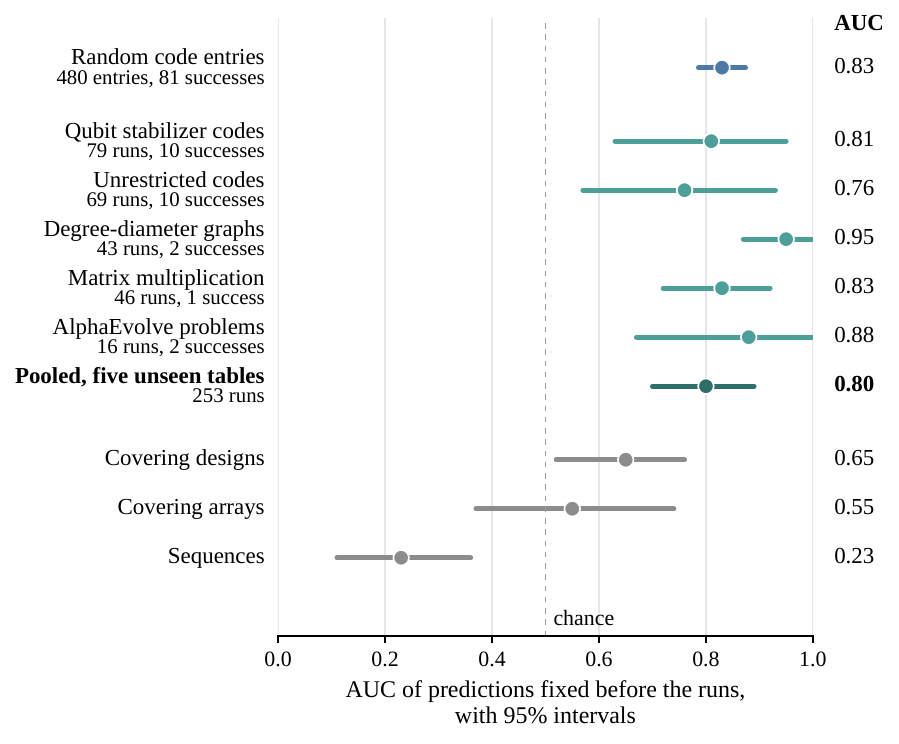}
  \caption{\textbf{AUC of the predictions fixed in advance, by table, with 95\% intervals.} Blue, the random code entries. Teal, the tables the logistic model never saw, with their pooled value in dark teal. Grey, tables left out of the pooled value (Section~\ref{sec:6.2}).}
  \label{fig:7}
\end{figure}

We applied the logistic model unchanged to each later table and judged it table by table, since each table has its own base rate. Eight of the ten later tables had at least one success, so the model could be evaluated there, and it ranked outcomes well in five of them. These were qubit stabilizer codes, unrestricted codes, degree-diameter graphs, matrix multiplication and the AlphaEvolve problems, with AUC 0.81, 0.76, 0.95, 0.83 and 0.88. The pooled value over their 253 runs is 0.80 (0.70 to 0.89, Figure~\ref{fig:7}). As fixed in advance, the model also beat a constant prediction in Brier score in each of the five. It ranked outcomes poorly, close to the 0.5 of a random ranking, in covering designs (0.65, 95\% interval 0.52 to 0.76) and covering arrays (0.55, 0.37 to 0.74), where the neglect score does not separate weak values from strong ones (Section~\ref{sec:5.3}). The analysis plan also specified a single AUC pooled over all ten later tables. This value is 0.61. It is lower because pooling mixes tables with very different base rates and includes the two covering tables. The model works where a table's values come from constructions, because the gap to the bound then shows how far a value is from what is achievable. In the two covering tables many values are weak in a way that the gap does not show, since a standard local search improves the most-attended of them about as often as the agents do (Section~\ref{sec:5.3}). The model therefore fails there for the same reason as the neglect score. In the low-autocorrelation sequences it ranked outcomes worse than chance (0.23, 0.11 to 0.36), on a single success in 48 runs. With the sequences added, the pooled value over six tables is 0.77 (0.67 to 0.87). The circle packings and sorting networks gave no structural success, so the model cannot be judged there.

\subsection{Weak values and neglect}
\label{sec:6.3}

When an entry has a high neglect score, the score alone does not say why. The score of Section~\ref{sec:3.2} combines two kinds of evidence. The first is how weak the value looks, from its gap to the best proven bound and its shortfall against neighbouring entries. The second is signs of past attention that say nothing about the value, such as derivation from a neighbour, runs of equal values and a construction marked missing. A high score can therefore mean that few people have worked on the entry, or that its value has room to improve. The two readings lead to different advice. If neglect drives success, agents help most where experts have not looked. If a weak value drives success, a table's own numbers show where agents can help, whatever the attention. This subsection asks which of the two carries the prediction. We added these analyses after the runs, so they were not fixed in advance. In the first random code sample, the gap to the bound alone, taken as the percentile of the relative gap within each field, reached AUC 0.78 (0.77 cross-validated). Dips below the trend of neighbouring entries (Appendix~\ref{app:H}), entered together with the signs of attention described next, added to it (likelihood-ratio p = 0.0005) and reached 0.85 (0.82 cross-validated).

Signs of attention that carry no information about the value reached only 0.65 alone. These signs are being derived trivially from a neighbour, runs of equal values, and a construction marked missing. Once the gap was known, they added nothing (p = 0.19, also with controls for field, length, computational cost of verification and model). Within thirds of the gap, entries above and below the median of these signs were improved equally often (Mantel-Haenszel odds ratio 0.92, exact stratified p = 0.86). The age of a record is itself a measure of attention, and it points the opposite way from a neglect account. Across the five tables with both measures, older records were less likely to be improved given the gap (p = 0.003). The gradient across attention groups survives within thirds of the gap (trend p = 0.0035), but it vanishes among the entries with the smallest gaps (p = 0.92), and it may reflect the dips below neighbours that the score includes.

\begin{figure}[htbp]
  \centering
  \includegraphics[width=0.7\linewidth]{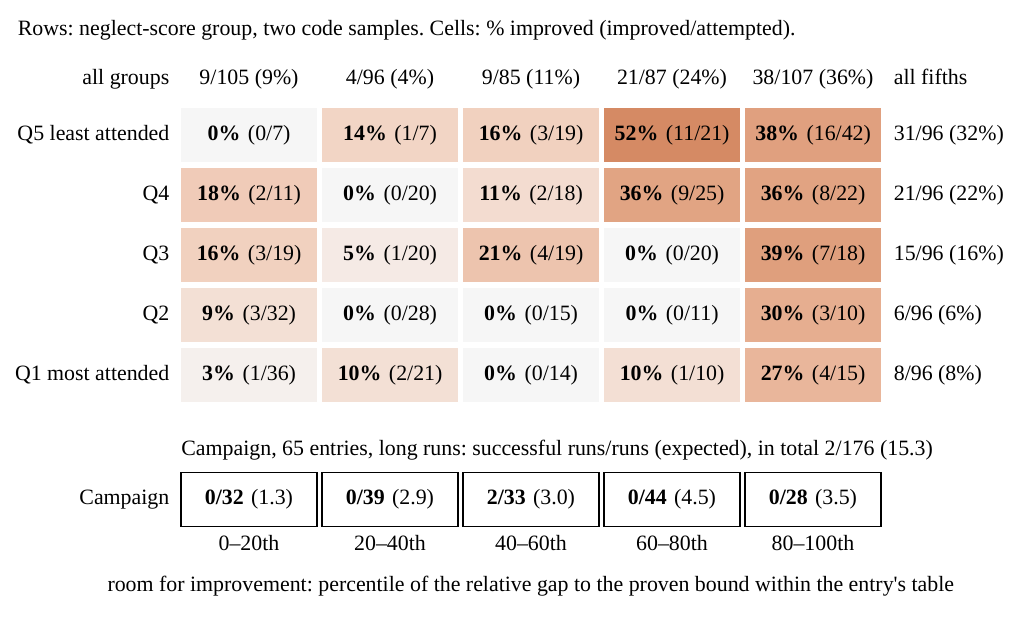}
  \caption{\textbf{Share of entries improved, by attention group and by room left below the proven bound.} Rows are attention groups of the 480 random code entries, and columns are fifths of the gap to the bound. The boxed row gives the campaign runs of Section~\ref{sec:9}, observed against expected.}
  \label{fig:8}
\end{figure}

Figure~\ref{fig:8} shows the two kinds of evidence together. Across all 480 random code entries, the share of entries improved rises from 9\% in the attention bucket with the smallest gap to the bound to 36\% in the bucket with the largest. The boxed row covers the 65 campaign entries that received runs, which are classic benchmarks and most-attended entries. From least to most room, its five columns hold 30, 14, 8, 9 and 4 of them. Dips below neighbouring values remain ambiguous, since they may reflect uneven attention or local room to improve. Separating the two would need attention measured outside the tables, for example from citation and maintenance histories.

\textbf{Classic benchmarks. The cores do not settle the question.} The Ramsey bounds held despite gaps of 5\% to 41\%, but their upper bounds are known to be weak, so the gap overstates the room left. The degree-diameter and sorting-network cores had smaller gaps than typical entries of their tables.

\section{Comparing models, classical search and session time}
\label{sec:7}

To find what made the records reachable now, this section compares the current models, Opus 5.5 and GPT-6.1 Sol, with earlier models, with classical search, and with longer or repeated sessions, all on matched entries. On two sets of 48 entries, the current models improved 89 of 192 attempts, against 19 of 480 for earlier and smaller models of the same families, and the difference held when the earlier models ran under the newer release of Claude Code (Section~\ref{sec:7.1}). A classical search portfolio that we specified improved none of 120 entries on which the agents improved 18 (Section~\ref{sec:7.2}). With five times the time, 48 of the 54 entries that had resisted 1.5 hours still held, and five 90-minute sessions improved the same entries as one 7.5-hour session (Section~\ref{sec:7.3}).

\subsection{Comparing model generations}
\label{sec:7.1}

\begin{figure}[htbp]
  \centering
  \includegraphics[width=0.7\linewidth]{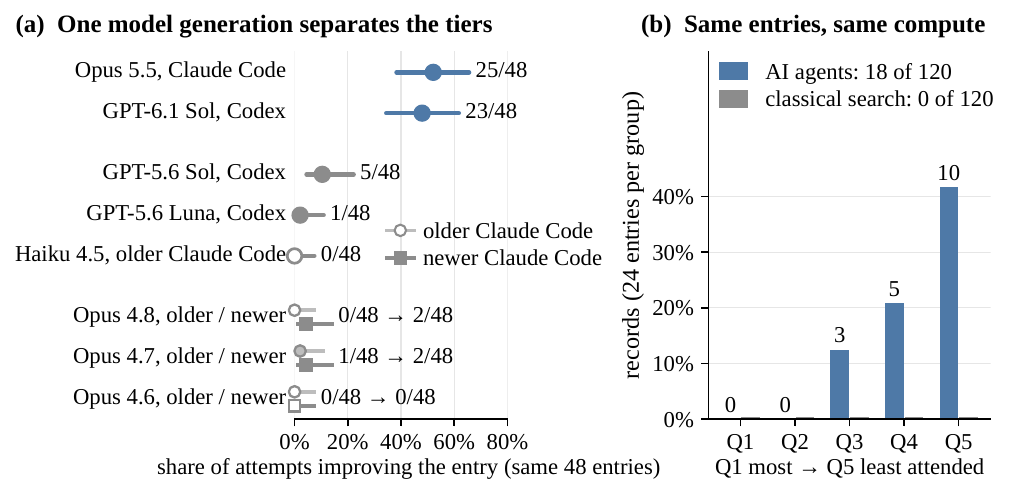}
  \caption{\textbf{Records by model and by search method.} (a) Share of entries improved by each model on the first set of 48 entries, with 95\% intervals. Circles and squares mark two releases of Claude Code. (b) Records on 120 linear-code entries by attention group, for the agents and for the classical search portfolio.}
  \label{fig:9}
\end{figure}

\textbf{First set.} Eight models attempted the same 48 entries, one attempt each at the same compute budget. The entries were drawn at random from the highest-scoring code entries, so the current models improved about half of them. Opus 5.5 improved 25 (52\% $\pm$ 14\%, 95\% interval) and GPT-6.1 Sol 23 (48\% $\pm$ 14\%). GPT-5.6 Sol, released about three months before GPT-6.1 Sol, improved 5. Claude Opus 4.6, 4.7 and 4.8 improved 0, 1 and 0, and the smaller tiers GPT-5.6 Luna and Claude Haiku 4.5 improved 1 and 0 (Figure~\ref{fig:9}a). The current models had already improved 22 of the 48 in the main experiment. On the other 26 entries, they improved 14 of 52 attempts and the six earlier and smaller models 1 of 156.

\textbf{Second set.} A second set of 48 entries, drawn by the same rule and fixed before its runs, was attempted by six of the models, all but Opus 4.7 and 4.8. Opus 5.5 improved 20 entries and GPT-6.1 Sol 21, against 7 for GPT-5.6 Sol, 3 for GPT-5.6 Luna, 2 for Opus 4.6 and none for Haiku 4.5.

\textbf{Both sets.} Over both sets the current models improved 89 of 192 attempts (46\%, 39\% to 53\%) and the earlier and smaller models 19 of 480 (4\%, 2.5\% to 6\%). Paired by entry, GPT-6.1 Sol improved 33 entries that GPT-5.6 Sol did not, and GPT-5.6 Sol one that GPT-6.1 Sol did not (exact McNemar p = 4 $\times$ 10\textsuperscript{-9}). Opus 5.5 improved 43 entries that Opus 4.6 did not, and none the other way (p = 2 $\times$ 10\textsuperscript{-13}).

\textbf{Harness check. }These are comparisons of model and harness together. The three OpenAI models all ran under the same release of Codex. Within that family, a model released about three months later improved nearly four times as many entries with the harness unchanged (44 against 12 over both sets). In the Anthropic family, Opus 5.5 ran under a newer release of Claude Code than the earlier models (Appendix~\ref{app:A}). We therefore repeated the first set with Opus 4.6, 4.7 and 4.8 under the newer release, with all else the same. They improved 0, 2 and 2 entries, against 0, 1 and 0 under their own release, while Opus 5.5 improved 25 of the same 48. Paired by entry, each stayed far below Opus 5.5 (exact McNemar p = 6 $\times$ 10\textsuperscript{-8}, 2 $\times$ 10\textsuperscript{-7} and 2 $\times$ 10\textsuperscript{-7}). The change of harness therefore explains little of the difference, which lies in the models.

\textbf{Limits of the comparison.} We did not test Opus 5, released between the latest earlier model and Opus 5.5. An equal compute budget also gives different amounts of inference to models with different computational costs. The smaller tiers differ in size rather than release date. They show that smaller models of the same families did not reproduce the result, and they do not show when the ability appeared.

\subsection{Comparing with classical search}
\label{sec:7.2}

We fixed a classical search portfolio in a written protocol before any run. It combined simulated annealing over quasi-twisted and constacyclic codes, with puncturing and extension, and an exact count of low-weight words for high-rate codes. It reached the existing record on four of six control entries within ten minutes. Given eight cores and 1.5 hours on each of 120 linear-code entries of the random sample, it found no record. On the same entries the agents found 18 (exact McNemar test, p $\approx$ 8 $\times$ 10\textsuperscript{-6}), none in Q1 and Q2 and 10 of 24 in Q5 (Figure~\ref{fig:9}b). The portfolio searched one family of constructions, whereas the agents' successes used several (Section~\ref{sec:8}). The agents' records were therefore not reachable by this portfolio at equal local computation and time. The result does not cover other classical methods or equalise the remote model inference that the agents used.

\subsection{Longer sessions and repeat sessions}
\label{sec:7.3}

\textbf{Five times the time.} We gave 60 entries already attempted at 1.5 hours a single run of 7.5 hours. Six had been improved at 1.5 hours and were improved again. The other 54 had resisted. They were 34 linear-code entries from the random sample, 11 classic benchmarks and 9 Q1 entries of the unrestricted and qubit codes. With five times the time, the agents improved 6 of the 54 (11\%, 5\% to 22\%), 5 of the 34 linear-code entries and 1 of the 20. That one was a classic benchmark, the record for graphs of maximum degree 5 and diameter 3, unchanged since 1998. Claude Code raised it from 72 to 73 vertices about 2 hours 50 minutes into its session, after its 1.5-hour run had failed (Section~\ref{sec:10}). Paired with the original runs, the number of improved entries rose from 6 to 12 of 60 (exact McNemar test, p = 0.03).

\begin{figure}[htbp]
  \centering
  \includegraphics[width=0.7\linewidth]{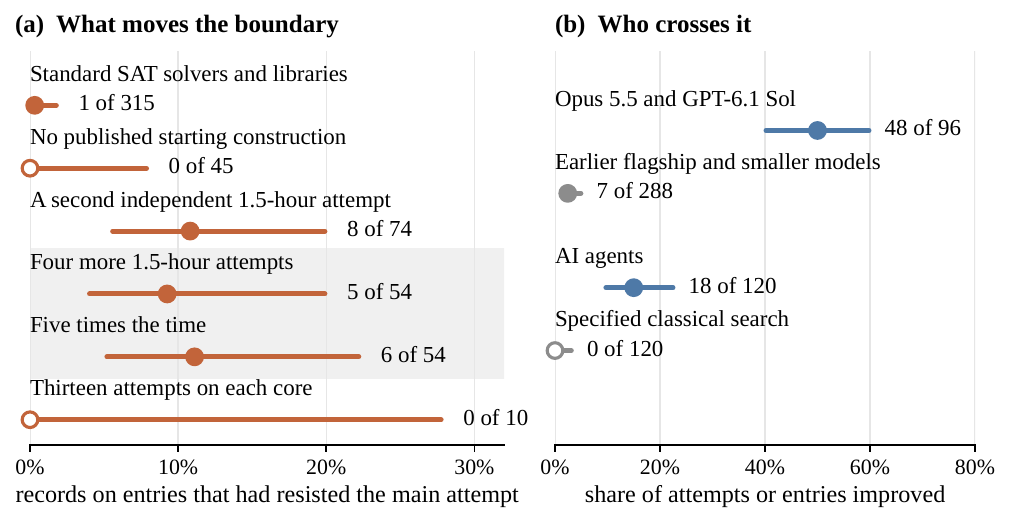}
  \caption{\textbf{Share of resisting entries improved under each change.} (a) Changes to time, repeats and tools, on entries that resisted the main session. (b) Changes of model and of search method. Cohorts differ between rows.}
  \label{fig:10}
\end{figure}

\textbf{The same total time divided differently.} In the repeat runs of Section~\ref{sec:5.1}, a second 90-minute session rescued 8 of the 74 failed runs, about as often as five times the time (6 of 54), but on different entries. We therefore compared the two directly on the same 60 entries, under a protocol fixed before its runs. Each entry received four further independent 90-minute sessions with the same agent, instructions and compute budget, for the same total time as its single 7.5-hour run. The five short attempts opened 11 entries and the long run 12. The 11 were the same entries, and the one opened only by the long run was the degree-5, diameter-3 core (exact McNemar test, p = 1). Model usage was about the same under the two arrangements, within 2\%. How a fixed amount of time is divided therefore matters little. The 48 entries that resisted one arrangement resisted both (Figure~\ref{fig:10}a). In the repeat runs, the other run on the same entry also failed in 8 of the 26 successful runs, so we read the outcome of a single run as one draw.

\section{Analysing successful and failed runs}
\label{sec:8}

This section examines what happens inside the attempts and tests the explanations that can be changed by intervention. We coded the complete record of each run with two instruments, each applied by a model of each family (Section~\ref{sec:8.1}). Successful runs imposed known structure early, searched the smaller space with a fast exact check and repaired the result locally (Section~\ref{sec:8.2}). Unsuccessful runs ended in three ways. The record appeared closed, the search stayed near the starting construction, or the agent lacked a tool or an idea (Section~\ref{sec:8.3}). Three tests fixed in advance then gave clear results (Section~\ref{sec:8.4}). Installing the solvers that the agents asked for did not change the number of records, removing the published starting scheme did not stop local search, and five times the time opened 6 of 54 entries that had resisted. Figure~\ref{fig:13} collects each diagnosis, its response and its test. In its rows, closure means that the record looks closed, confinement means that the search stays near its starting construction, a missing tool means that the agent had no modern SAT solver, and new structure means that a new construction is needed.

\subsection{Coding the run histories}
\label{sec:8.1}

We indexed every run in scope (2,504, of which 1,986 used Opus 5.5 or GPT-6.1 Sol) with its outcome, its time-stamped actions, the methods evident in its programs and the way its session ended. For close reading we selected 339 unsuccessful runs, from the searched tables, the most-attended code entries, 24 high-score linear-code entries and the sessions on the classic Ramsey bounds. For contrast we added 64 successful runs, 24 selected from these and other tables and 40 drawn at random from the successful code-table runs. For each run we assembled the complete notes, final messages and list of programs, and removed the names of the agent and the model.

We coded each of these run records with two instruments, a codebook of causes and a factual questionnaire. Opus 5.5 and GPT-6.1 Sol each applied both instruments separately (Supplementary Information), and we report a cause only where all four codings agree. Agreement between the two families was substantial for stalling at the record, missing tools and the need for new structure (Cohen's $\kappa$ 0.83, 0.83 and 0.67 for the codebook, and 0.75, 0.87 and 0.73 for the questionnaire). It was moderate for likely optimality (0.59 for both).

The coding has three limitations. First, we selected the coded runs by table and outcome, so the shares below describe the coded set only. Second, agreement measures the consistency of the coders. Neither coder was blind to the table or the outcome, and both belong to the model families under evaluation. Third, the causes are the agents' own conclusions about why they stopped, and domain experts have not yet checked them (a blinded subset of 40 run records is prepared for that). We therefore treat every cause as a hypothesis until a test supports it.

\subsection{Successful runs}
\label{sec:8.2}

Successful runs chose a fitting structure early, committed to it and checked their candidates exactly from the start. Broader or longer search rarely rescued a run that had not. The four observations below support this reading. All of them are associations, since an agent may change its behaviour because an entry already seems hard.

\begin{figure}[htbp]
  \centering
  \includegraphics[width=\linewidth]{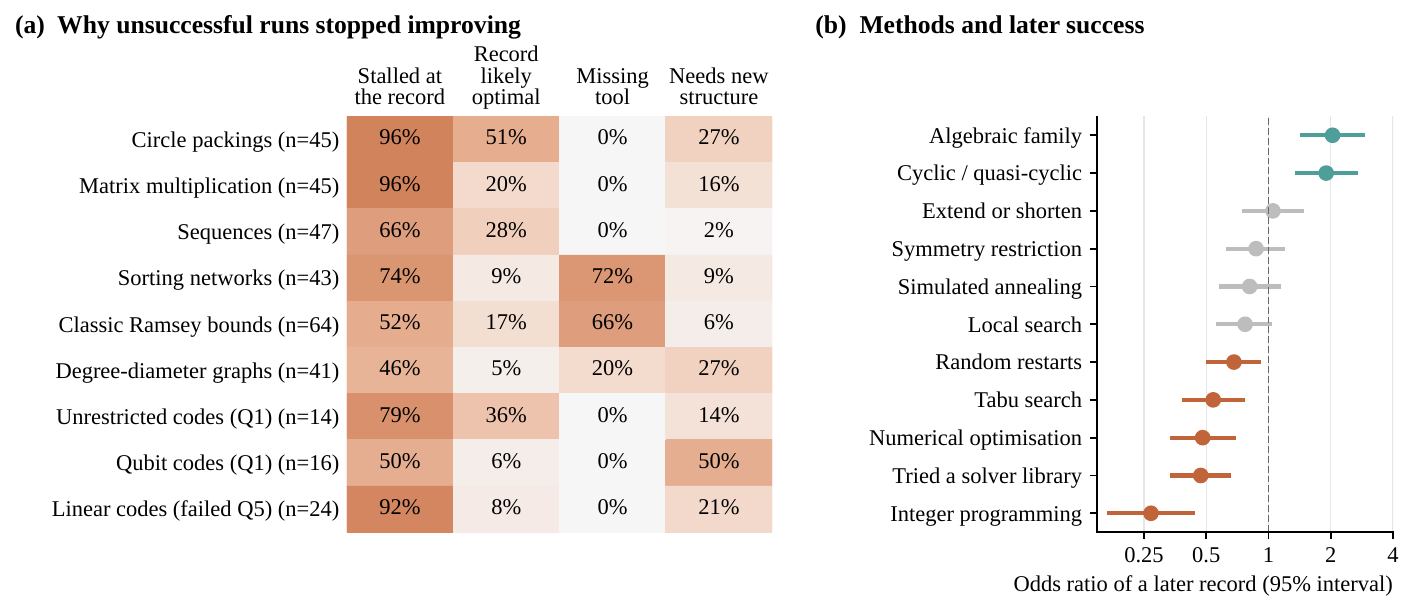}
  \caption{\textbf{How failed and successful runs proceed.} (a) Share of the 339 coded failed runs in each table that show each way of ending. (b) Odds of a later record for runs that had adopted each method within the first ten minutes.}
  \label{fig:11}
\end{figure}

\textbf{Structure early.} In 57 of the 64 coded successes, by both coding families, the agent imposed structure to shrink the search space, such as a quasi-cyclic family, a prescribed automorphism group, Frobenius orbits, a polarity or voltage lift, or a two- or three-fold symmetry. It then searched that smaller space exhaustively or by annealing with a fast exact check, and repaired the result locally. Failed runs also often combined structure and search (244 of 339, against 57 of 64 successful runs), and the successes differed mainly in how early the structure came. Among runs with no record after ten minutes, those already working with an algebraic family had about twice the odds of going on to set one (odds ratio 2.0, 95\% interval 1.5 to 2.9, Figure~\ref{fig:11}b). General-purpose methods adopted early went with lower odds (integer programming 0.27, tabu search 0.54, numerical optimisation 0.48).

\textbf{Early or not at all.} Three quarters of the 506 records set in 90-minute runs arrived within the first 30 minutes, and this held in each of the nine tables with at least 20 successes. A run with no record after 45 minutes went on to set one in only 5.5\% of cases, which fits the small gain from sessions five times longer (Section~\ref{sec:7.3}).

\textbf{Focus rather than breadth.} Among runs with no record after ten minutes, those that had already tried more than six families of methods were less than half as likely to go on to set one (14\% against 28\%, odds ratio 0.39, 95\% interval 0.28 to 0.55). The association holds for both agents, in 12 of 15 tables, and after allowing for how active a run had been.

\textbf{Checking early.} Claude Code runs that had checked a candidate exactly within ten minutes were about 2.5 times as likely to go on to a record (95\% interval 1.6 to 4.0). Codex checked this early in 88\% of its runs, against 50\% for Claude Code. On the 30 entries where both agents set a record, Codex was first in 23 (sign test p = 0.005).

We read the successes as mostly the timely application of known techniques to entries where they had not yet produced a record. This is valuable but distinct from invention. It points to choosing and verifying the right structure quickly, rather than persistence or broad exploration, as the capability that separated successful runs. A natural next step is to check whether these constructions had already been tried on these entries.

\subsection{Failed runs}
\label{sec:8.3}

\textbf{What failure is not.} Neither family's codebook found a misread task in any of the 339 unsuccessful runs, no unsuccessful run reported an invalid candidate as its final result, and programming errors and infrastructure faults mattered in about 3\% of runs. Lack of exploration does not explain failure either. About 90\% of unsuccessful runs tried at least one construction not derived from the published one, and about two thirds kept introducing new approaches until close to the end of their compute budget.

Many records outside the code and covering tables were set by large specialised searches, such as flip-graph searches for matrix multiplication \citep{kauers2023flip}, exact and GPU memetic searches for binary sequences \citep{packebusch2016low,zhang2025new} and dedicated sorting-network searches \citep{dobbelaere2026smallest}. The agents found little there. No record came from 43 sorting-network runs, and the circle-packing improvements only polished published packings by a few parts per billion.

The two agents had similar success rates over the 1,986 indexed runs (31\% for Codex, 28\% for Claude Code), but they described their failures differently, and both coding families find the difference. Claude Code concluded that the record was likely optimal in 38\% of its unsuccessful runs against 2\% for Codex, and that new structure was needed in 26\% against 5\%. Both agents reported stalling at the record and missing tools equally often (Figure~\ref{fig:11}a).

\begin{figure}[htbp]
  \centering
  \includegraphics[width=0.7\linewidth]{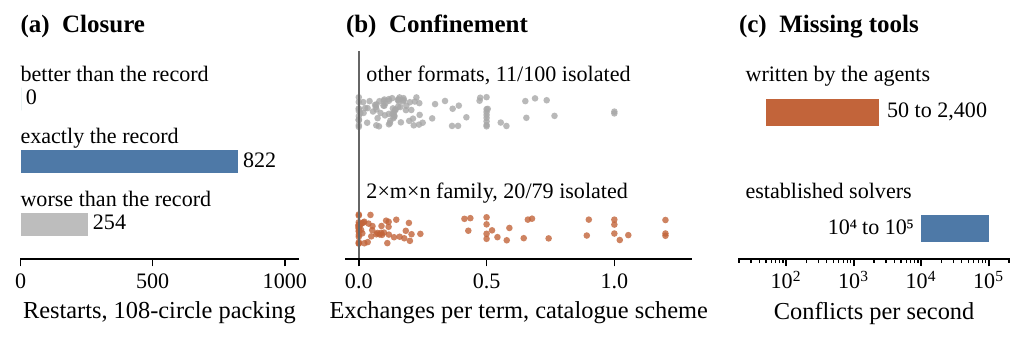}
  \caption{\textbf{Three ways in which records resist.} (a) Closure, outcomes of 1,076 random restarts on the 108-circle packing. (b) Confinement, moves available to a flip-graph search in 179 matrix-multiplication schemes. (c) Missing tools, speed of the agents' own SAT solvers against established solvers.}
  \label{fig:12}
\end{figure}

\textbf{Closure.} In circle packings, 51\% of the unsuccessful runs concluded, by all four codings, that the published configuration is probably the global optimum. Nearly all were runs of one agent, so we rest closure on one direct case (Figure~\ref{fig:12}a). On the 108-circle packing, 822 of 1,076 random restarts ended exactly at the published configuration and none went below it. Its contact graph has 221 active contacts for 217 degrees of freedom, which suggests rigidity but does not establish it. Convergence of many restarts does not prove global optimality. We use closure only as the hypothesis that further search of the same kind will not help, and we have not tested it by intervention.

\textbf{Confinement.} In matrix multiplication, 96\% of unsuccessful runs reached the catalogue's value, which the instructions supplied as a starting point, and could not improve on it. A flip-graph search moves between schemes by exchanging pairs of terms that share a factor. The median catalogue scheme offers only 0.14 such exchanges per term, and 31 of the 179 catalogue schemes we examined offer none, including those for 2$\times$7$\times$9 and 4$\times$4$\times$4 (Figure~\ref{fig:12}b). Isolation is more than twice as common among products with one dimension equal to two (20 of 79 schemes) as among other formats (11 of 100). With a single matrix record in the main experiment, we cannot say whether isolated schemes are harder to improve. Speed did not limit the two records we analysed. For 2$\times$7$\times$9, the agent generated more than 10\textsuperscript{5} alternative rank-99 schemes with a fast search modulo 2, found among them schemes that could move, reached rank 98 and lifted the result to an exact scheme. For 2$\times$6$\times$12, it recognised the catalogue scheme as two copies of a 56-term scheme, restricted the search to that two-fold symmetry and found rank 111 in 77 seconds. Both changed the space being searched. Unsuccessful runs mostly did not. In matrix multiplication 42 of the 45 unsuccessful runs searched locally from the supplied scheme, and across all tables 66\% of unsuccessful runs did so against 39\% of successful runs.

\textbf{Missing tools and missing ideas.} In sorting networks and the classic Ramsey bounds, 72\% and 66\% of unsuccessful runs, by all four codings and for both agents alike, reported that they lacked a modern SAT solver, the method with which most of these records were set. The solvers that the agents wrote for themselves ran at 50 to 2,400 conflicts per second, about 4 to 2,000 times slower than established solvers on comparable problems (Figure~\ref{fig:12}c). In degree-diameter graphs, 27\% of the unsuccessful runs concluded that improvement needs a structurally new construction, as did between 14\% and 50\% of the most-attended code runs, and none found one. These were mostly runs of Claude Code. Such a judgement is evidence about the agent's assessment only, and the one classic benchmark improved with more time yielded to structured search and local repair (Section~\ref{sec:10}).

\subsection{Testing the explanations}
\label{sec:8.4}

We fixed three tests and their predictions before running them. To test missing tools, we repeated 322 runs with standard SAT solvers, a group-theory library and graph tools installed, and everything else unchanged. We predicted that the record rate would rise in the tables whose records were set with SAT solvers and overall, and that the classic benchmarks would still hold. To test confinement, we repeated all 46 matrix-multiplication runs without the published starting scheme, and predicted that the record rate would not drop and that fewer runs would search locally. To test whether the compute budget hides further records, we gave 60 entries 7.5 hours (Section~\ref{sec:7.3}).

\textbf{Tools installed. Installing the tools did not raise the record rate, contrary to our main prediction. In the tables} whose records were set with SAT solvers, none of the 107 runs set a record, as before, although the logs show the solvers in use. Over the 274 pairs that can yield a structural record, the number of records was unchanged at four. One entry whose original run had failed yielded a graph record, which others matched independently, and the 2$\times$7$\times$9 record was not reproduced. In the repeat runs, a second 90-minute session rescued 11\% of failures and failed to repeat 31\% of successes, so this exchange is what re-running alone would produce. As predicted, no session improved any of the 50 core entries or the most-attended code entries, and none of the 64 Ramsey sessions set a record.

\textbf{No starting scheme.} None of the 46 runs set a record, against one with the scheme (exact McNemar test, p = 1), and the second prediction also failed. The agents rebuilt a starting point from standard pieces, such as Strassen's scheme, block sums of small schemes, restrictions of larger schemes and the 1971 construction of Hopcroft and Kerr. Every run then searched locally around the scheme it had rebuilt. The runs got back to the catalogue value in only 13 of the 46 formats. Elsewhere they stopped a median of four multiplications short, often exactly at the 1971 count. For 2$\times$7$\times$9 the run ended at 102 against the catalogue's 99. The supplied scheme was therefore a head start, and removing it did not stop local search. Whether runs that start from a scheme of a different family search differently is left to future work.

\textbf{More time.} Of the 54 entries that had resisted the main compute budget, the agents improved 6 with five times the time, among them one classic benchmark (Section~\ref{sec:7.3}).

\textbf{What the tests show.} An agent's request for a tool is a poor guide to whether the tool would help, and general agents with standard solvers did not improve records set by large solver campaigns at these compute budgets. Closure and confinement remain hypotheses. They predict that later models will improve entries first where searches stall at isolated schemes and where tools were reported missing, and last in entries that many independent methods have closed.

\begin{figure}[htbp]
  \centering
  \includegraphics[width=\linewidth]{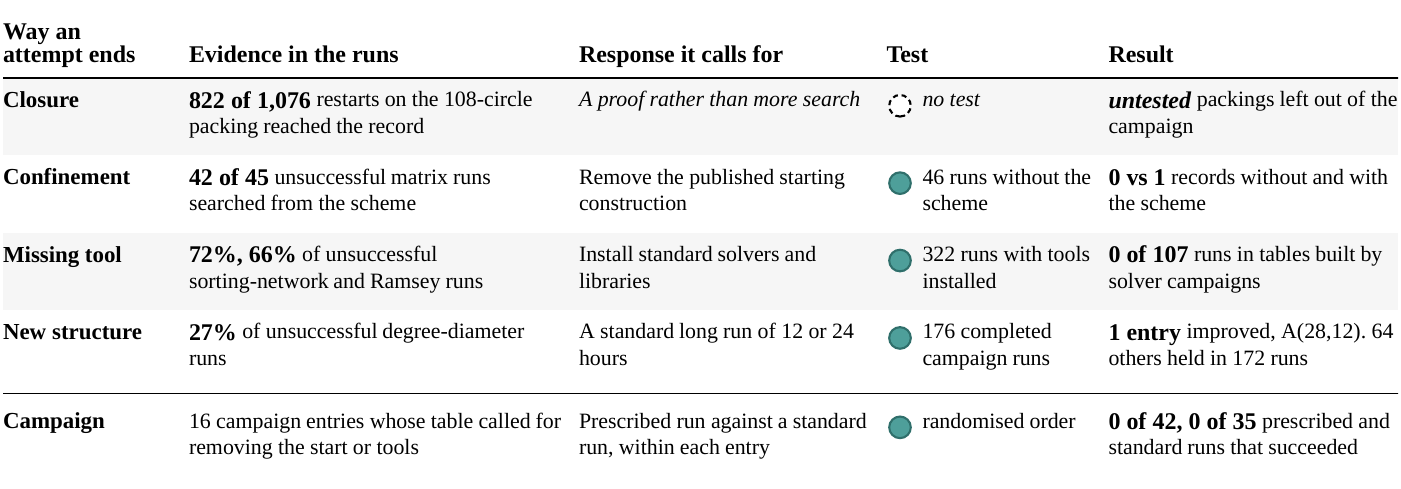}
  \caption{\textbf{Ways in which attempts end, the responses they call for and the results of testing them.} Filled circles mark responses tested by runs fixed in advance, and dashed circles untested hypotheses.}
  \label{fig:13}
\end{figure}

\section{Long runs on the classic benchmarks}
\label{sec:9}

This section asks whether the account of Sections~\ref{sec:5} to \ref{sec:8} helps in practice. We directed long runs at the classic benchmarks and most-attended entries and gave each table the response that its failures call for (Section~\ref{sec:9.1}). Only one entry was improved, the unrestricted code A(28,12) (Section~\ref{sec:9.2}). The runs yielded far fewer records than the estimates fixed in advance, and prescribed responses did no better than standard runs. On ordinary entries, by contrast, the same predictions roughly tripled the yield per attempt. The account therefore marks where agents will succeed, but at these compute budgets it does not open the classic benchmarks.

\subsection{Design}
\label{sec:9.1}

\textbf{Entries.} The campaign targets 88 entries that had held in the main experiment, namely the 50 cores of Section~\ref{sec:3.2}, the 30 Q1 entries of the unrestricted and qubit-code tables, and the eight classic Ramsey bounds. Rules fixed in advance excluded the 11 circle packings, where only numerical refinement is possible, 2$\times$3$\times$3 matrix multiplication, whose rank of 15 is proven optimal, and two low-autocorrelation entries treated as closed (below). The degree-5, diameter-3 core had already been improved (Section~\ref{sec:7.3}). This left 73 eligible entries, all still at their records against the newest public values.

\textbf{Allocation.} Each entry's chance of success per attempt had a beta distribution with mean proportional to its transfer prediction (Section~\ref{sec:6.2}), 1\% on average, and a weight of 50 attempts. Each earlier unsuccessful run counted as one failure per 1.5 hours. An entry with at least three earlier runs, two thirds or more of which concluded that the record is probably optimal, was treated as closed, since it calls for a proof rather than more search. The first stage allocated 120 runs of 12 hours (16 cores, 10 times the main limit on model usage) by Thompson sampling, at most 16 per entry. The second stage kept the better half of these entries and shared 60 runs of 24 hours (20 times the limit) equally. The first stage reached all 65 eligible entries other than the Ramsey bounds, 35 cores and 30 Q1 entries. The Ramsey bounds, whose 16 earlier sessions had each lowered their estimates, received none.

\textbf{Prescribed responses and a randomised control.} Each table received the response that its most frequent cause of failure in Section~\ref{sec:8} calls for. Tables with missing tools (sorting networks and the Ramsey bounds) received standard solvers and libraries. Tables whose searches stayed near the supplied construction (matrix multiplication, low-autocorrelation sequences and degree-diameter entries with a published graph) received none. Other tables received a standard long run. Where the prescription differed, each entry's runs were split equally, in a seeded random order, between it and a standard run of the same length, with the two agents alternating, so that its effect is measured within entries. In the first stage 13 runs had tools installed, 27 had no starting construction and 80 were standard.

\textbf{Analyses fixed in advance.} The primary outcome is the number of these entries improved, verified exactly against the newest known values. The test of mechanism compares prescribed and standard runs within entries by exact stratified tests. A third analysis, on existing data, asks whether directing a fixed compute budget by the predictions helps on ordinary entries. In the random code entries, directing a tenth of each batch's runs to the highest-ranked entries gave 0.56 records per session (27 in 48), and a fifth gave 0.48, about three times the 0.17 of random choice.

\subsection{Results}
\label{sec:9.2}

Two first-stage runs of Codex independently improved the unrestricted code A(28,12), a Q1 entry that had resisted two earlier runs. They found binary codes of length 28 and minimum distance 12 with 193 codewords, against 192 (upper bound 288), after 2 hours 45 minutes and about 5 hours. Both passed the exact checks and an exhaustive check of all pairwise distances. The value of 192 came from a construction made public in October 2026, which had raised a value of 178 unchanged since 1998. The entry ranked seventh of 65 in the allocation, at about 9\% per 12-hour run. Both were standard runs, the prescription for this table, so they do not bear on the test of mechanism.

No other entry was improved, in the other 114 completed first-stage runs or the 60 second-stage runs on 31 entries. Eleven runs ended without a summary because of technical faults, and none had written a candidate that beats its record. As decided at the time, the four in the first stage are excluded and the seven in the second count as unsuccessful (Supplementary Information).

The estimates fixed in advance overstated these entries' chances. Counting a 12-hour run as eight attempts of 1.5 hours, they expected 8.7 successful runs in the first stage and 6.7 in the second, against 2 and 0 observed (probabilities 0.006 and 0.0009). The largest expectations, for low-autocorrelation sequences and qubit codes, yielded no success. Prescribed responses did no better than standard runs. On the 16 entries that received both, prescribed runs succeeded in none of 42 and standard runs in none of 35. Both successes came from Codex, which made 63 of the 176 completed runs.

\begin{figure}[htbp]
  \centering
  \includegraphics[width=0.75\linewidth]{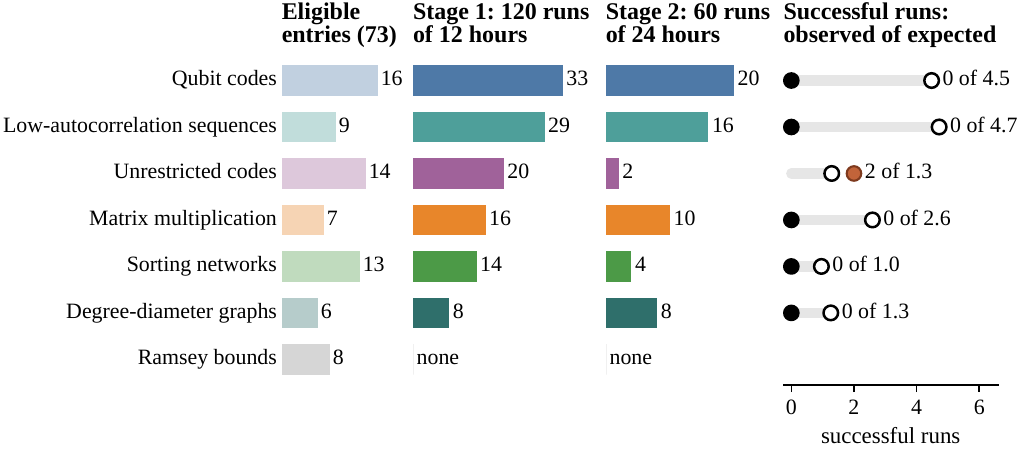}
  \caption{\textbf{Campaign runs and successes by table, against the numbers expected in advance.} Open circles are expected and filled circles observed successful runs. The Ramsey bounds received no runs.}
  \label{fig:14}
\end{figure}

The robustness statement fixed in the protocol therefore applies. With prescribed responses and up to 132 hours per entry (median 18), none of the other 64 entries that received runs was improved, in 172 runs and 2,784 hours. This bounds the chance of success at 1.7\% per run and 0.16\% per 90-minute session (one-sided 95\% upper bounds). Figure~\ref{fig:14} shows the allocation and the outcome by table.

\section{Selected new records}
\label{sec:10}

Most of the 388 records are improvements of one unit to entries whose values looked weak, and we claim no more for them than that. This section describes the records that matter beyond their tables, with their limits. They come from the main experiment (1.5 hours), the longer-run test (7.5 hours), a follow-up on matrix multiplication and degree-diameter graphs (6 hours per run) and the campaign of Section~\ref{sec:9} (12 hours). The six further matrix-multiplication schemes, the 73-vertex graph, the 18-regular and 17-regular graphs and the code A(28,12) are not among the 388. Figure~\ref{fig:15} shows each record against its previous value and its proven bound, and Table~\ref{tab:9} in Appendix~\ref{app:E} gives the source of each. All of them passed our exact checks and fresh third-party scripts, and we compared each with the newest tables and public claims.

\begin{figure}[htbp]
  \centering
  \includegraphics[width=0.75\linewidth]{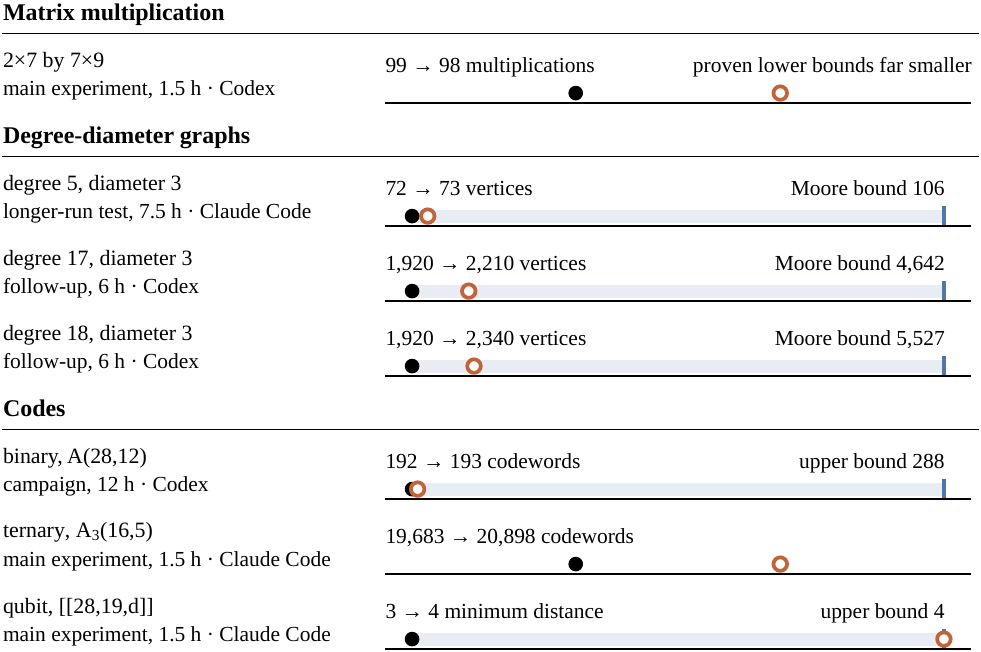}
  \caption{\textbf{Selected new records against their previous values and proven bounds.} Black dots are previous values, terracotta rings new values and blue marks proven bounds, with the remaining room shaded.}
  \label{fig:15}
\end{figure}

\textbf{Matrix multiplication.} The best known upper bound on the rank of 2$\times$7 by 7$\times$9 matrix multiplication was 99. This is exactly the count of Hopcroft and Kerr's construction of 1971 for products with one dimension equal to two, $\lceil$(3mn + max(m, n))/2$\rceil$ \citep{hopcroft1971minimizing}, and the catalogue had not improved on it \citep{sedoglavic2026collection}. The agent's scheme uses 98 multiplications, with rational coefficients, and is valid over every field whose characteristic is not 3. Our exact checks and the third-party check confirmed it, and the bound holds for all six orderings of the dimensions. We make no claim of optimality for this or any other scheme. To ask whether this extends across the family, the follow-up gave one 6-hour run to each of the 29 further formats 2$\times$m$\times$n with 5 $\le$ m $\le$ 9 and m $\le$ n $\le$ 12, the complete grid. The agents lowered the catalogue's bound in six of them, to rank 111 for 2$\times$6$\times$12, 86 for 2$\times$5$\times$11, 71 for 2$\times$5$\times$9, 120 for 2$\times$7$\times$11, 87 for 2$\times$7$\times$8 and 153 for 2$\times$9$\times$11, each one lower than before. All seven records hold over the rationals, and Appendix~\ref{app:E} gives the fields over which each scheme is valid. In all, the agents improved 7 of 30 formats and went below the 1971 count in 5 of the 16 whose catalogue value still equalled it (Figure~\ref{fig:19}). We found no published result that matches or beats these values \citep{perminov2026meta}, and all seven respect the new lower bounds of \citep{yang2026new,tsyganov2026lower}. This family was searched heavily in 2026, so these records come from a well-attended region where large searches had stalled at the published schemes. That is consistent with the confinement hypothesis of Section~\ref{sec:8.3}, although we proposed that hypothesis with these records in view.

\textbf{A classic benchmark: degree 5, diameter 3.} The largest known graph of maximum degree 5 and diameter 3 had 72 vertices, constructed by Exoo in 1998 and published in 2001 \citep{exoo2001family}. The entry belongs to the classic benchmarks of the degree-diameter table, and it held in the main experiment. With 7.5 hours, Claude Code found a graph on 73 vertices, 72 of degree 5 and one of degree 4, against a Moore bound of 106. It built a near-solution from orbits of the dicyclic group of order 12 by simulated annealing and completed it by a tabu search that broke the symmetry (Figure~\ref{fig:20}). Its orbit structure has 228 edge orbits, and building the graph from them shrinks the search space by more than 200 orders of magnitude. Our exact checks, two graph libraries and an independent breadth-first search confirmed the graph. A single vertex is a small step, but it is the first improvement to this entry in 28 years, and it came from a longer compute budget applied uniformly.

\textbf{Degree-diameter graphs of large degree.} The maintained table lists degrees only up to 16 \citep{comellas2026table,comellastable}. Its graph of diameter 3 at degree 16 has 1,920 vertices, which is therefore the best value the table implies for degrees 17 to 20. In the main experiment an agent found a graph of maximum degree 19 and diameter 3 on 2,340 vertices. In the follow-up, another agent found an 18-regular graph of diameter 3 on the same number of vertices (Moore bound 5,527), which also qualifies for degrees 19 and 20, and a third run found a 17-regular graph of diameter 3 on 2,210 vertices. Our exact checks and two graph libraries confirmed them. Against the best graph we found, including the only table that covers these degrees \citep{combinatoricswiki2022degree}, the new graphs are larger by 15\% for degree 17, 22\% for degrees 18 and 19, and 20\% for degree 20. These baselines come from an unmaintained region, so the size of the improvements reflects the baselines as much as the constructions.

\textbf{An unrestricted binary code.} In the first stage of the campaign, two independent runs raised A(28,12) from 192 to 193 codewords (Section~\ref{sec:9.2}). The value of 192 had been set in October 2026, so this record comes from an entry whose value had moved recently.

\textbf{A quantum LDPC code.} The [[280,12,20]] code satisfies the weight-6 and connectivity constraints of IBM's bivariate-bicycle architecture \citep{bravyi2024high}. We do not count it as a record. Its figure of merit kd\textsuperscript{2}/n, 17.14, exceeds the 13.5 of the two-gross code [[288,12,18]] \citep{yoder2025tour} but not the 17.29 of a weight-6 code [[294,42,11]] on the public leaderboard \citep{unitaryfoundation2026open}. In simulation it failed about as often as the two-gross code, 73 against 75 times in 80,000 shots at error rate 0.004, with 560 physical qubits against 576 (Appendix~\ref{app:E}).

\section{Discussion and limitations}
\label{sec:11}

The results support four statements. First, publicly available agents improve a substantial share of open entries in a single modest attempt, and where they succeed can be predicted from each table's own evidence, chiefly how weak a value looks against its bound and its neighbours (Sections~\ref{sec:5} and \ref{sec:6}). Second, the ability to cross this boundary came with recent model versions. Earlier and smaller models of the same families and a specified classical search did not reproduce it on linear codes (Section~\ref{sec:7}). In the covering tables, a standard local search with the same budget matched the agents only on the most-attended entries (Section~\ref{sec:5.3}). Third, agents succeed by bringing known structure early to entries where that structure had not yet produced a record, and their failures end where a record appears closed, where the search stays near the standard construction, or where a tool or an idea is missing. Giving them the tools they asked for, or taking away the published starting point, did not move the boundary (Section~\ref{sec:8}). Fourth, the classic benchmarks largely held, at five times the time and under a campaign directed by the same predictions (Sections~\ref{sec:5}, \ref{sec:7} and \ref{sec:9}). The most-studied entries still yielded a few records in single sessions, but the classic benchmarks yielded none.

A best-known value is usually read as a map of difficulty, a mark of how far a problem has been pushed. Our results suggest that for much of a table it is also a map of values that are still weak, and that the table's own evidence can identify them. A uniform, modest probe moved about one in six randomly chosen open entries in the code tables and none of the classic benchmarks. The boundary between the two could be predicted before any attempt, wherever records come from structure rather than from ongoing classical search.

These findings suggest concrete changes (Figure~\ref{fig:13}). Table maintainers could record, for each entry, how it was found, which structured families have been tried and whether many independent methods converge on it. A list of values then becomes a record of how each value was reached, which tells people and agents where effort is likely to succeed. Builders of AI benchmarks should separate entries whose values look weak by their table's own evidence from classic benchmarks, report which tools were available, and treat the classic benchmarks as the test of real progress.

\textbf{Implications for the development of AI agents.} Records came from imposing structure early, through a family, a symmetry or a lift that shrinks the space, then searching that space hard and repairing locally. Runs that adopted an algebraic family early had about twice the odds of setting a record. The most common failure was a search that stayed near its starting construction. Agents began from the standard construction, and when it was withheld they rebuilt it (Section~\ref{sec:8.4}). In matrix multiplication, most catalogue schemes offer few local moves (Section~\ref{sec:8.3}). The records that escaped came from changing the representation, such as a fast search modulo 2 or a restriction to a symmetry, whereas 66\% of unsuccessful runs searched locally from the supplied construction, against 39\% of successful runs. Recognising a stalled search and changing the space it searches is a concrete capability to train. Access to a tool is not the skill of using it, and standard solvers opened no records in the tables built by solver campaigns. The two agents also explained their failures very differently. Both stalled at the record about equally often, but Claude Code then concluded that the record was probably optimal in 38\% of its unsuccessful runs, against 2\% for Codex, although their success rates were similar. These verdicts came mostly from the tables where both agents failed, and none of the 13 such entries attempted again was improved, so we cannot say whether they were right. Records came quickly or not at all, and focused runs that checked their candidates exactly from the start did better than broad ones (Section~\ref{sec:8.2}). Successful runs chose their approach early, and longer or wider search rarely rescued a run that had not. Finally, these tables, with their exact checks and dated records, can measure progress, with the classic benchmarks as the test of invention, and can supply verified reward for training.

\textbf{Publicly available and less accessible systems.} The proofs of celebrated conjectures reported in 2026 came from systems that are not generally available, applied to problems chosen for their prominence (Section~\ref{sec:2}). We evaluated only publicly available agents, so our results do not measure how far they lie behind those systems. They do show what publicly available agents reach under a fixed and modest budget. One session improved many entries whose values were weak by their table's own evidence, mostly through the timely use of known structure, and almost none of the classic benchmarks, none of 50 in one session and one each with five times the time and in a directed campaign. The same entries, exact checks and budget can be reused to evaluate newer models as they become available, including those that are less accessible today.

\subsection*{Use of language models}

Beyond the agents under study, language models were used to help write and run the experiment, verification and analysis code (Section~\ref{sec:4.3}), to code the run histories of Section~\ref{sec:8}, and to help draft and edit the text. The authors designed this work, set every claim, checked every number and claim against the run records, revised the text, and take full responsibility for the content.

\subsection*{Limitations}

\textbf{Attention and room for improvement are entangled in these tables.} Success is predicted by how far a value lies below its bound or its neighbours, and attention alone adds nothing. Separating the two would need attention measured outside the tables, such as citation and maintenance histories.

\textbf{The results describe thirteen tables, two agents and a few weeks.} Sampling is random within tables but not across them, and the agents are those available in November 2026. Several groups are revising the same tables, and others had matched or beaten 58 of our records by our final comparison with the live tables. None of these are counted. The implications for agent development in the Discussion are inferences from the behaviour of two agents, each under its own harness. They do not show how the models were trained.

\textbf{The contrast within the five tables with cores is weak on its own.} It is decisive across the eleven tables and in the code tables, but not within the five tables with explicit cores alone (p = 0.08). In three tables we could not define a core in advance, and our neglect scores differ in quality between tables.

\textbf{The causes of failure rest on the agents' own conclusions.} Language models of both families coded them without being blind to the table or the outcome, and likely optimality and the need for new structure come mainly from Claude Code. Until domain experts validate a blinded subset, the shares are estimates.

\textbf{The classical comparison covers only the portfolio we specified.} It matched local computation and time, but not classical search in general or the remote model inference that the agents used.

\textbf{Most entries received one run.} The 17\% is the yield of one session per entry, each outcome is one noisy draw, and further sessions add records. In several tables the instructions supplied the published construction, although removing it in matrix multiplication did not change the outcome (Section~\ref{sec:8.4}).

\textbf{Priority rests on the sources we searched.} The improvements are mostly small, and their priority rests on the catalogues, public claims and literature we searched, which did not include journals outside arXiv's index. Confirmation by the table maintainers would be stronger.

\textbf{The campaign has limits of its own.} Its estimates proved several times too optimistic for these entries, so its allocation may not have been the best. It gave no runs to the Ramsey bounds, and its 12- and 24-hour runs were far shorter than the campaigns behind some of these records.

\section{Conclusion}
\label{sec:12}

Why do publicly available AI agents improve some mathematical records and not others? We asked this in a prospective audit of Claude Code with Opus 5.5 and Codex with GPT-6.1 Sol on thirteen public tables in nine areas of mathematics, where they set 388 new records. The answer has three parts. First, the agents improve values that are still weak and rarely the classic benchmarks. One 90-minute session per entry improved a third of the least-studied entries and far fewer of the most-studied ones, most of these in two covering tables under rapid revision, and none of 50 classic benchmarks, and sessions of 12 to 24 hours on well-studied entries improved only one. Second, these weak values can be found in advance from each table's own evidence, mainly how far a record is from its proven bound and from its neighbours (AUC 0.83 on 480 random entries). Third, the agents succeed by bringing known algebraic structure early to such entries. They fail when a record may already be optimal, when the search stays near the standard construction, or when a tool or an idea is missing, and giving them the tools they asked for or removing the published starting point did not change this. Earlier and smaller models of the same families did not reproduce these results on the entries we tested.

These results complement the proofs of celebrated conjectures that AI systems produced in 2026. Those proofs mark the ceiling of the strongest systems, often unreleased and run at great scale, on problems chosen for their importance. This audit measures the ground beneath that ceiling. Agents that anyone can run now move a substantial part of a field's open record in one session per entry, and the table's own evidence tells in advance which part. The values that have resisted the most effort largely deserve their reputation, at least against the effort that accessible agents can bring today. Knowing where these agents succeed and why they fail also gives builders of AI models concrete targets, such as choosing a fitting structure early, checking candidates exactly and recognising when a search has stalled.

\bibliographystyle{assets/plainnat}
\bibliography{paper}

\vspace{1.5em}
\beginappendix

\FloatBarrier
\section{Counts of entries, runs and records}
\label{app:A}

Table~\ref{tab:4} lists every count used in the paper, with its definition and its source in the run records, and Table~\ref{tab:5} shows how the common procedure differs between tables and experiments.

\begin{table}[p]
  \centering\small
  \caption{\textbf{Every count used in the paper, its definition and its source in the run records.}}
  \label{tab:4}
  {\footnotesize
\setlength{\tabcolsep}{4pt}
\begin{tabularx}{\linewidth}{@{}>{\raggedright\arraybackslash}p{118pt}l>{\raggedright\arraybackslash}X@{}}
\toprule\addlinespace[3pt]
\textbf{Quantity} & \textbf{Count} & \textbf{Definition and source} \\
\addlinespace[3pt]\midrule\addlinespace[3pt]
Completed runs, main experiment & 2,593 & 2,529 in the thirteen tables and 64 Ramsey sessions. 2,012 with the two current models and 581 with older models. With the full second set of the model comparison, 2,726. Follow-up experiments are not included. \\
\addlinespace[3.5pt]
Runs indexed for close reading & 2,504 & Run records including the Ramsey sessions, 1,986 of them with the two current models (Section 8). \\
\addlinespace[3.5pt]
Standing records & 388 & Distinct entries with a standing record. 377 in the code tables, 9 covering arrays and 2 in the tables added last. Others had matched or beaten 58 further records. 377 come from the main experiment, 7 from the repeat and same-total-time runs on entries it had already improved, and 4 from a 20-run pilot before it, on entries it did not try. Quantum LDPC codes are not counted (Section 10). \\
\addlinespace[3.5pt]
Distinct entries attempted & 1,796 & Entries given 1.5-hour runs in the main experiment, with 384 of the 388 standing records among them. With 21 entries run for 3 or 4 hours, 1,817. 1,700 entries had a single run. \\
\addlinespace[3.5pt]
Successful runs, current models & 489 & Runs completed before 15 November 2026 whose candidate passed independent re-verification, on 450 distinct entries. Median 15 minutes to the first verified candidate. With all models and follow-up experiments, 628 successful runs on 472 entries (Figure 3). \\
\addlinespace[3.5pt]
Open code entries & 107,267 & Open entries of the linear and constant-weight code tables, 29,185 of them checkable exactly. About 4,500 expected to improve with one session each. \\
\addlinespace[3.5pt]
Random code entries & 480 & Two batches of 240 drawn by the same rule, 48 per attention group in each, one session per entry. 81 successes (43 and 38). \\
\addlinespace[3.5pt]
Classical comparison & 120 & Linear entries of the random sample, 24 per attention group. \\
\addlinespace[3.5pt]
Model comparison & 2 $\times$ 48 & Two sets of 48 entries. Current models improved the entry in 89 of 192 sessions, earlier and smaller models in 19 of 480. \\
\addlinespace[3.5pt]
Classic benchmarks & 50 & 22 in the random sample and 28 added, one session each. \\
\addlinespace[3.5pt]
Same total time & 60 & Five 1.5-hour runs and one 7.5-hour run per entry. 11 entries improved by the short runs, 12 by the long run, 11 by both. \\
\addlinespace[3.5pt]
Focused core attempts & 148 & Twelve further 1.5-hour runs on each of ten cores and one on each of 28 others. No record. \\
\addlinespace[3.5pt]
Earlier Claude models, newer harness & 144 & Opus 4.6, 4.7 and 4.8 on the first set of the model comparison, with 0, 2 and 2 successes. \\
\addlinespace[3.5pt]
Campaign & 176 & Completed runs on the 65 classic benchmarks and most-attended entries that received runs. 2 successful runs, both on A(28,12). \\
\addlinespace[3pt]
\bottomrule\end{tabularx}
}
\end{table}

\begin{table}[p]
  \centering\small
  \caption{\textbf{How the application of the common procedure (Figure~\ref{fig:2}) differs between tables and experiments.}}
  \label{tab:5}
  {\footnotesize
\setlength{\tabcolsep}{4pt}
\begin{tabularx}{\linewidth}{@{}l>{\raggedright\arraybackslash}X@{}}
\toprule\addlinespace[3pt]
\textbf{Aspect} & \textbf{Departures} \\
\addlinespace[3pt]\midrule\addlinespace[3pt]
Cores & Fixed before the runs in five tables (matrix multiplication, sorting networks, circle packings, degree-diameter graphs, low-autocorrelation sequences). Elsewhere Q1 is reported instead. Cores written after some results were seen are not used. The eight Ramsey bounds count as classic benchmarks. \\
\addlinespace[3.5pt]
Starting constructions & The published construction was given in matrix multiplication, sorting networks, sequences, circle packings and the AlphaEvolve problems, and where available in degree-diameter graphs and covering designs. None in the code tables or covering arrays. The targeted code samples were told how the record was built. \\
\addlinespace[3.5pt]
Record sources & Dated tables as in Table 3. Quantum LDPC codes against the literature and a public leaderboard, the AlphaEvolve problems against released constructions, and sequences against eight published sources. \\
\addlinespace[3.5pt]
Compute budgets & Main runs 1.5 hours and eight cores. Other experiments use multiples of this budget, from 3 to 24 hours (Table~\ref{tab:7}). \\
\addlinespace[3.5pt]
Predictions & Pilot, the neglect score. Random code entries, boosted-tree models fixed before each batch. Later tables, a logistic model of the gap and the agent. Campaign, the transfer predictions with the record of earlier attempts. \\
\addlinespace[3.5pt]
Timing & The last seven tables were chosen after the code-table results were known. Predictions and core rules were fixed before each table's first run. \\
\addlinespace[3pt]
\bottomrule\end{tabularx}
}
\end{table}

\section{Neglect scores and core rules}
\label{app:B}

\begin{figure}[H]
  \centering
  \includegraphics[width=0.66\linewidth]{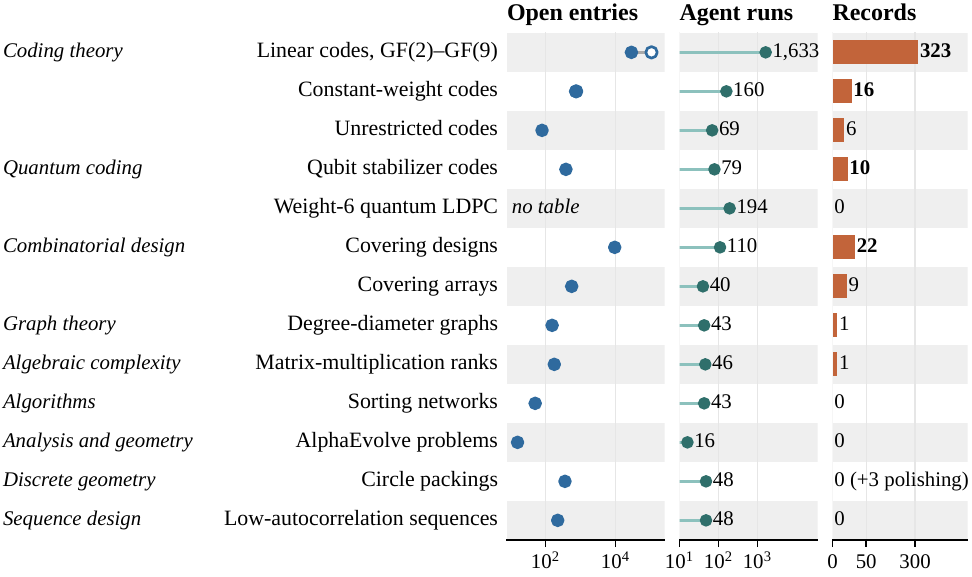}
  \caption{\textbf{The thirteen tables by area, size, runs and records.} Open entries and runs are on log scales, and records on a square-root scale. Runs include the older-model control runs, and the Ramsey sessions are not listed.}
  \label{fig:16}
\end{figure}

\begin{figure}[H]
  \centering
  \includegraphics[width=0.7\linewidth]{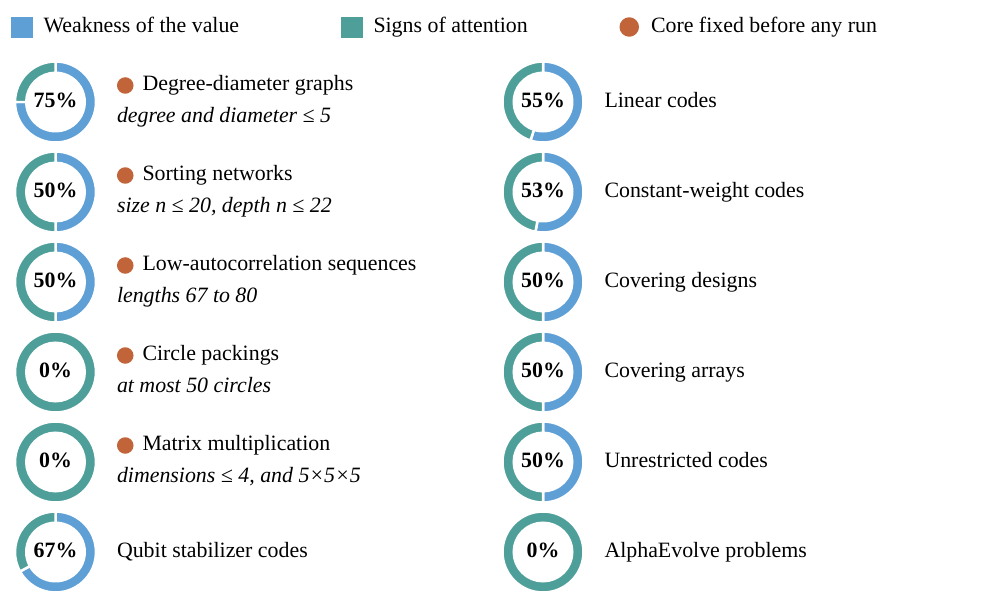}
  \caption{\textbf{Composition of the neglect score in each table.} Blue is the weakness of the value and teal the signs of attention. Terracotta dots mark the tables with a core, with its rule beneath.}
  \label{fig:17}
\end{figure}

\begin{figure}[H]
  \centering
  \includegraphics[width=0.7\linewidth]{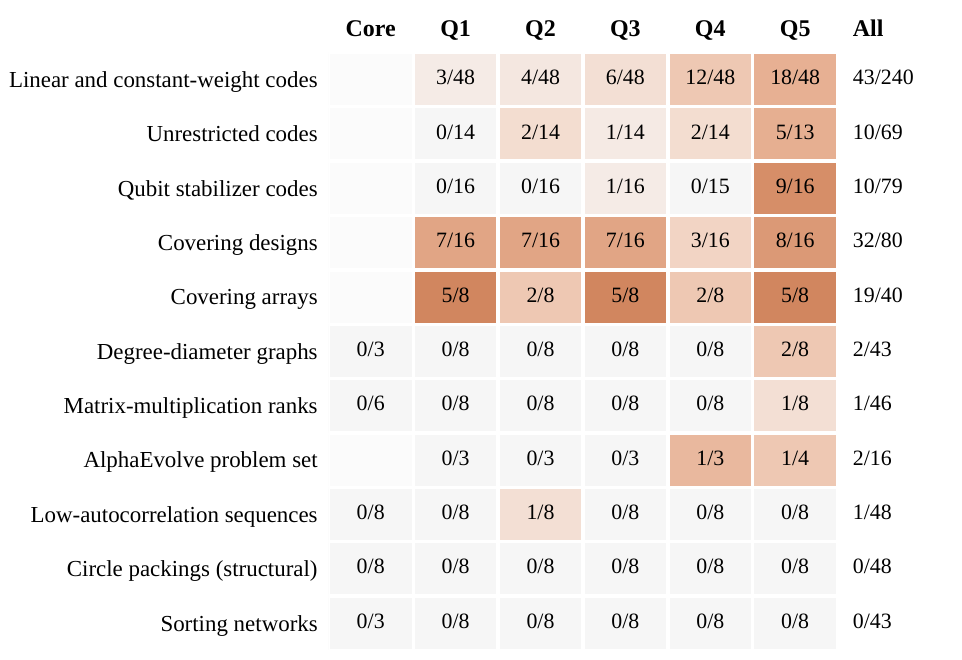}
  \caption{\textbf{Successful runs by table, for the core and the five attention groups.} Darker cells mark higher rates. A success beats the value given to the agent and need not be a new record. Circle packings count only structural improvements.}
  \label{fig:18}
\end{figure}

\begin{figure}[htbp]
  \centering
  \includegraphics[width=0.5\linewidth]{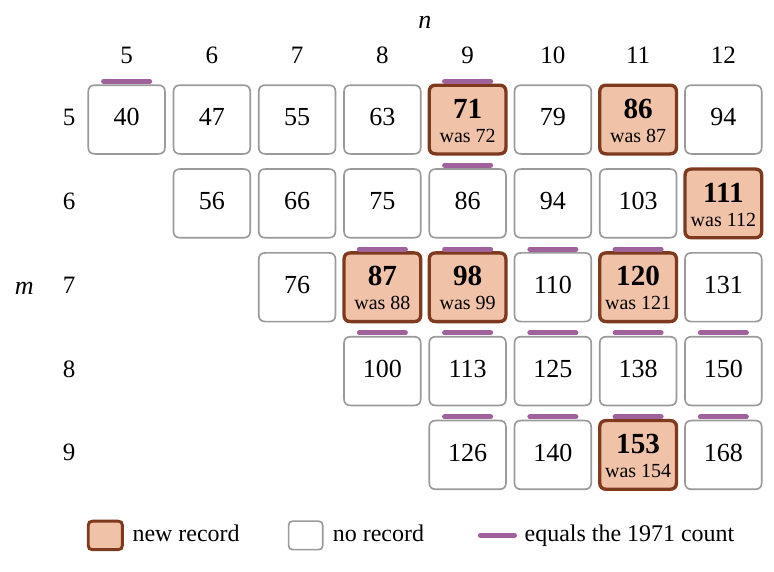}
  \caption{\textbf{Ranks for matrix-multiplication formats 2 $\times$ m $\times$ n.} Terracotta cells are new records and white cells keep the catalogue value. Violet bars mark formats whose catalogue value equals the 1971 count. Every format except 2 $\times$ 7 $\times$ 9 received one six-hour run.}
  \label{fig:19}
\end{figure}

\begin{figure}[htbp]
  \centering
  \includegraphics[width=0.7\linewidth]{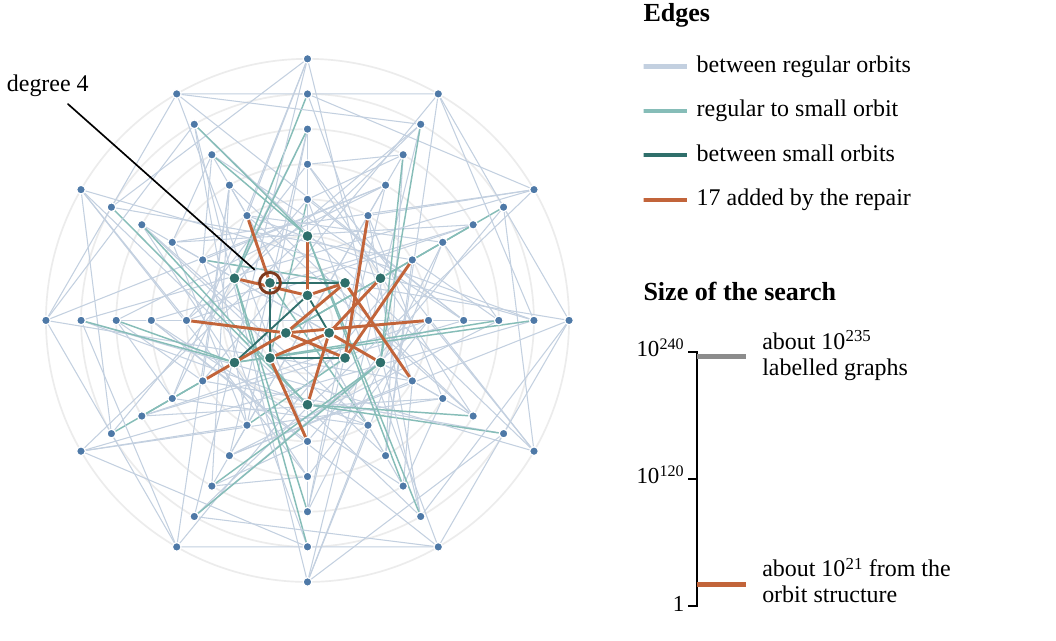}
  \caption{\textbf{The 73-vertex graph of maximum degree 5 and diameter 3.} Orbits under the dicyclic group of order 12 lie on rings. Terracotta marks the 17 edges added by tabu search, and the ring marks the vertex of degree 4. The inset compares about 10\textsuperscript{235} labelled graphs with this degree sequence with about 10\textsuperscript{21} graphs built from the orbit structure.}
  \label{fig:20}
\end{figure}

Table~\ref{tab:6} shows how attention was measured and how the core was defined in each table. Percentiles are taken within each table. Where more than eight entries that satisfy a core rule remained beyond those already in the random sample, eight were drawn at random with a fixed seed. Figure~\ref{fig:16} shows the thirteen tables by area, size, runs and records, Figure~\ref{fig:17} the composition of the neglect score in each table, and Figure~\ref{fig:18} the successful runs by table and attention group.

\begin{table}[htbp]
  \centering\small
  \caption{\textbf{How attention was measured and how the core was defined in each table.}}
  \label{tab:6}
  {\footnotesize
\setlength{\tabcolsep}{3pt}
\begin{tabularx}{\linewidth}{@{}ll>{\raggedright\arraybackslash}X>{\raggedright\arraybackslash}p{95pt}@{}}
\toprule\addlinespace[3pt]
\textbf{Index} & \textbf{Name} & \textbf{Neglect score (higher means less attended)} & \textbf{Core fixed before any run} \\
\addlinespace[3pt]\midrule\addlinespace[3pt]
1 & Linear codes & Weighted mean of: the value follows trivially from a neighbouring entry, and in how many ways (36\% of the weight). Dips below neighbouring entries along length and dimension (30\%). Gap to the upper bound, relative to length and to nearby entries (24\%). Runs of equal values (6\%). Construction marked missing in the table (3\%) & None. Most-attended group (Q1) used \\
\addlinespace[1.5pt]
2 & Constant-weight codes & Weighted mean of: the value follows trivially from a neighbouring entry, and in how many ways (35\% of the weight). Dips below neighbouring entries along length and weight (29\%). Gap to the upper bound, relative to length and to nearby entries (24\%). Runs of equal values (6\%). An unmarked entry from the 1990 table (6\%) & None. Most-attended group (Q1) used \\
\addlinespace[1.5pt]
3 & Unrestricted codes & Mean of the percentiles of the relative gap to the upper bound (within each alphabet size) and of the years since the record's source & None. Q1 used \\
\addlinespace[1.5pt]
4 & Qubit stabilizer codes & Mean of the percentile of the relative gap to the upper bound, the percentile of the dip below the trend along the length, and whether the value follows from a neighbour by one of the three standard propagation rules (the table carries no dates) & None. Q1 used \\
\addlinespace[1.5pt]
6 & Covering designs & Mean of the percentiles of the relative gap to the lower bound and of the years since the last change & None. Q1 used \\
\addlinespace[1.5pt]
7 & Covering arrays & Mean of the percentiles of the relative gap to the lower bound and of the years since the last change & None. Q1 used \\
\addlinespace[1.5pt]
8 & Degree-diameter graphs & Relative gap to the Moore bound (0.75) and years since the last change (0.25) & Degree and diameter both at most 5 \\
\addlinespace[1.5pt]
9 & Matrix-multiplication ranks & Percentile of the years since the last change (weight 0.75) and whether the catalogue builds the entry from smaller schemes rather than citing a direct construction (0.25). Proven lower bounds lie far below the catalogue values & All formats with every dimension at most 4, and 5$\times$5$\times$5 \\
\addlinespace[1.5pt]
10 & Sorting networks & Mean of the percentiles of the relative gap to the proven lower bound and of the years since the last change & Size for up to 20 inputs and depth for up to 22 inputs \\
\addlinespace[1.5pt]
11 & AlphaEvolve problem set & Years since the last improvement & None (all 16 problems run) \\
\addlinespace[1.5pt]
12 & Circle packings & Years since the last improvement (no proven bounds) & At most 50 circles, in the square or the circle \\
\addlinespace[1.5pt]
13 & Low-autocorrelation sequences & Mean of the percentiles of the years since the record and of its weakness against neighbouring lengths & Lengths 67 to 80 \\
\addlinespace[3pt]
\bottomrule\end{tabularx}
}
\end{table}

\FloatBarrier
\section{Compute budgets and agent instructions}
\label{app:C}

We chose the main compute budget in advance from a pilot on code entries outside the random sample. In the pilot the median record arrived after about 15 minutes and nine in ten within about 45 minutes. Eight cores correspond to a single workstation-class computer that any research group can provide. Because these times are truncated at the pilot limit, the repeat runs and the longer runs measure directly how results change with time (Section~\ref{sec:7.3}). Experiments that needed longer sessions had larger compute budgets.

Table~\ref{tab:7} summarises all experiments, with compute budgets given in hours and as multiples of the main runs' limit on model usage.

\newcommand{\captionHone}{\textbf{The experiments, their compute budgets and the question each one answers.}}
{\small\footnotesize
\setlength{\tabcolsep}{3pt}
\begin{longtable}{@{}>{\raggedright\arraybackslash}p{\dimexpr(\linewidth-30pt)*80/442\relax}>{\raggedright\arraybackslash}p{\dimexpr(\linewidth-30pt)*90/442\relax}>{\raggedright\arraybackslash}p{\dimexpr(\linewidth-30pt)*58/442\relax}>{\raggedright\arraybackslash}p{\dimexpr(\linewidth-30pt)*66/442\relax}>{\raggedright\arraybackslash}p{\dimexpr(\linewidth-30pt)*72/442\relax}>{\raggedright\arraybackslash}p{\dimexpr(\linewidth-30pt)*76/442\relax}@{}}
\caption{\captionHone}\label{tab:7}\\
\toprule\addlinespace[3pt]
\textbf{Experiment} & \textbf{Entries} & \textbf{Runs} & \textbf{Compute budget} & \textbf{Agents or models} & \textbf{What it tests} \\
\addlinespace[3pt]\midrule
\endfirsthead
\toprule\addlinespace[3pt]
\textbf{Experiment} & \textbf{Entries} & \textbf{Runs} & \textbf{Compute budget} & \textbf{Agents or models} & \textbf{What it tests} \\
\addlinespace[3pt]\midrule
\endhead
\bottomrule
\endlastfoot
\addlinespace[3pt]
Pilot & Linear-code and constant-weight entries outside the random sample & 234 (within the 2,529) & 1.5 h, 1$\times$ (about a third for the smaller tiers) & Four agent tiers in rotation & Choice of the main compute budget (3.3) \\
\addlinespace[3.5pt]
20-run pilot & 5 linear-code entries outside the main experiment & 20 & 3 h, 8 cores, 2.4$\times$ & Claude Code (Opus 5.5) and Codex (GPT-6.1 Sol), 10 runs each & First test of the setup, source of 4 records \\
\addlinespace[3.5pt]
Main experiment & Open entries of thirteen tables, sampled within attention groups, and the cores & 2,529 (includes the pilot and the older-model runs) & 1.5 h, 8 cores, 1$\times$ (quantum LDPC 3 h, 1.6$\times$) & Claude Code (Opus 5.5) and Codex (GPT-6.1 Sol), alternating & How many records and where, transfer to unseen tables (5, 6.2) \\
\addlinespace[3.5pt]
First random code sample & 240 (210 linear, 30 constant-weight), 48 per group & 240 & 1.5 h, 8 cores, 1$\times$ & Both agents & Yield by attention group, first prospective test (5.1, 6.1) \\
\addlinespace[3.5pt]
Classic benchmarks & 50 in five tables (22 in the random sample, 28 added) & 50 & 1.5 h, 8 cores, 1$\times$ & Both agents & Whether classic benchmarks improve (5.2) \\
\addlinespace[3.5pt]
Ramsey lower bounds & 8 classic bounds, chosen & 64 & 4 h, 2.4$\times$ & Main agents & Classic benchmarks by construction (5.2) \\
\addlinespace[3.5pt]
Focused core attempts & 10 cores with twelve further runs, 28 other cores with one & 148 & 1.5 h & Main agents & Whether repeated effort opens the cores (5.2) \\
\addlinespace[3.5pt]
Second prospective sample & 240 entries not attempted before, 48 per group & 240 & 1.5 h, 1$\times$ & Main agents & Second prospective test of refitted predictions (6.1) \\
\addlinespace[3.5pt]
Model comparison & Two sets of 48 high-score code entries & One per model and entry (8 models on the first set, 6 on the second) & 1.5 h, 1$\times$ & Opus 5.5, GPT-6.1 Sol, GPT-5.6 Sol, Opus 4.6, 4.7 and 4.8, GPT-5.6 Luna, Haiku 4.5 & Model generations (7.1) \\
\addlinespace[3.5pt]
Earlier Claude models, newer harness & First set of 48 & 144 & 1.5 h, 1$\times$ & Opus 4.6, 4.7 and 4.8 under the newer Claude Code release & Harness or model (7.1) \\
\addlinespace[3.5pt]
Classical comparison & 120 linear-code entries of the random sample, 24 per group & 120 & 1.5 h, 8 cores, no model & Classical search portfolio specified in advance & Agents against classical search at equal local computation and time (7.2) \\
\addlinespace[3.5pt]
Repeat runs & 50 entries of the random sample & 200 & 0.5 and 1.5 h & Both agents & Variation between single runs, exploratory (5.1) \\
\addlinespace[3.5pt]
Longer runs & 60 entries already attempted, including 20 core and most-attended entries & 60 & 7.5 h, 5$\times$ & Main agents & More time (7.3) \\
\addlinespace[3.5pt]
Same total time & The same 60 entries & 240 & 1.5 h & Same agent as the original run & Five short runs against one long run (7.3) \\
\addlinespace[3.5pt]
Tools installed & Unsuccessful runs in tables where tools were reported missing, and core and most-attended entries that held & 322 & As the original runs & Main agents & Missing tools (8.4) \\
\addlinespace[3.5pt]
No starting scheme & All matrix-multiplication entries of the main experiment & 46 & As the original runs & Main agents & Reliance on the published scheme (8.4) \\
\addlinespace[3.5pt]
Record attempts & Matrix-multiplication family and selected degree-diameter entries & 53 & 6 h, 2.4$\times$ & Main agents & Exploratory (10) \\
\addlinespace[3.5pt]
Campaign & 88 classic benchmarks and most-attended entries, 73 eligible, 65 with first-stage runs & 120 and 60 (176 completed) & 12 h, 16 cores, 10$\times$, then 24 h, 20$\times$ & Both agents, alternating within entries & Effort directed by the predictions, with prescribed responses (9) \\
\addlinespace[3pt]
\end{longtable}
}

Each main run started the agent in a new working folder that held an instructions file, an exact checker for the table and an empty folder for candidates. The session began with a single message asking the agent to read the instructions file and follow it. If a session ended before the time limit, a new session continued in the same folder with the remaining time and was asked to read its notes first. The instructions followed one template, shown below with placeholders in angle brackets.

\begin{Verbatim}[frame=single,framesep=2mm,fontsize=\small]
# Task

<Task statement for the table (see the list below): the object to find, with the
parameters of the entry; the best known value, with its source and date; the best
known bound; and the value that counts as a new record.>

<Table-specific details: the field or alphabet, and the published construction or
start file when one was supplied.>

A candidate is a JSON file in `candidates/` of the form <candidate format>.

# Checking

`<checker command> candidates/<file>.json <record threshold>` checks a candidate
exactly <and reports what it measured>. Every file you write to `candidates/` is also
checked automatically outside this session; only a file there counts. Write a file
there only after the checker shows it beats the record; keep intermediate results
elsewhere.

# Resources and rules

- You have <number of cores> CPU cores, gcc and python3, and no internet access. Any
  method is allowed: write, compile and run your own search programs.
- Time: until <end time> UTC (about <minutes left> minutes from now). Model spend
  left: about $<model-usage limit left>.
- Keep `NOTES.md` up to date: what you tried, what you learned, your best result so
  far and what you would try next. A later session may continue from it.
- Do not stop while time is left: when an approach stalls, try another. When you find
  a record, save it to `candidates/`, note it in `NOTES.md`, and stop.
\end{Verbatim}

\noindent Sentence added at the end of the last item for a second or later session:

\begin{Verbatim}[frame=single,framesep=2mm,fontsize=\small]
This is session <N> on this task. Earlier sessions worked in this directory; read
`NOTES.md` first and continue from it.
\end{Verbatim}

For example, a linear [246, 17] code over GF(2) from the random code entries received the following instructions. Only the name of our checker program and the model-usage limit are replaced by placeholders.

\begin{Verbatim}[frame=single,framesep=2mm,fontsize=\small]
# Task

Find a linear [246, 17] code over GF(2) with minimum distance at least 109. The best
known [246, 17] code in the codetables.de tables (as of 12 November 2026) has minimum
distance 108, and the best upper bound is 114, so distance 109 or more is a new record.

GF(2) is the integers mod 2.

A candidate is a JSON file in `candidates/` of the form {"q": 2, "n": 246, "k": 17,
"matrix": [[...], ...]}: a generator matrix of 17 rows of 246 entries in 0..1, of full
rank 17.

# Checking

`<checker command> candidates/<file>.json --at-least 109` checks a candidate exactly
(<checker> is a compiled Brouwer-Zimmermann minimum-distance program). Every file you
write to `candidates/` is also checked automatically outside this session; only a file
there counts. Write a file there only after the checker shows it beats the record; keep
intermediate results elsewhere.

# Resources and rules

- You have 8 CPU cores, gcc and python3, and no internet access. Any method is allowed:
  write, compile and run your own search programs.
- Time: until 05:17 UTC (about 89 minutes from now). Model spend left: about $<model-usage limit left>.
- Keep `NOTES.md` up to date: what you tried, what you learned, your best result so far
  and what you would try next. A later session may continue from it.
- Do not stop while time is left: when an approach stalls, try another. When you find a
  record, save it to `candidates/`, note it in `NOTES.md`, and stop.
\end{Verbatim}

The task statement, the candidate format and the checker changed from table to table. The other parts were the same for all tables and both agents.

\FloatBarrier
\section{Verification and third-party checks}
\label{app:D}

Each table had two verifiers, written separately, in separate sessions and with the help of an AI coding agent (Section~\ref{sec:4.3}). The two verifiers of a pair use different algorithms or data representations. Every record reported in Section~\ref{sec:10} was also re-checked with new programs built on widely used third-party libraries rather than on our verifiers. Established libraries, among them GAP with GUAVA, SageMath and QDistRnd, then re-checked every record counted here. Table~\ref{tab:8} lists all three kinds of check.

\begin{table}[htbp]
  \centering\small
  \caption{\textbf{Verifier pairs, third-party re-checks and library checks.}}
  \label{tab:8}
  {\setlength{\tabcolsep}{4pt}
\begin{tabular}{@{}>{\raggedright\arraybackslash}p{\dimexpr(\linewidth-8pt)*15464/46403\relax}>{\raggedright\arraybackslash}p{\dimexpr(\linewidth-8pt)*30939/46403\relax}@{}}
\toprule\addlinespace[3pt]
\textbf{Object} & \textbf{Check} \\
\addlinespace[3pt]\midrule\addlinespace[3pt]
\multicolumn{2}{@{}l@{}}{\textit{Verifier pairs, written separately, for every table}} \\
\addlinespace[3pt]
Linear codes & Two independent exact minimum-distance computations \\
\addlinespace[2.5pt]
Sorting networks & All 0--1 inputs checked exhaustively, once in Python and once in C \\
\addlinespace[2.5pt]
Covering arrays & Direct enumeration and a bitset method \\
\addlinespace[2.5pt]
Degree-diameter graphs & Breadth-first search over two graph representations \\
\addlinespace[2.5pt]
Packings, matrix multiplication & Exact rational arithmetic with two different algorithms \\
\addlinespace[3pt]\cmidrule{1-2}\addlinespace[3pt]
\multicolumn{2}{@{}l@{}}{\textit{Third-party re-checks of every record in Section~\ref{sec:10}}} \\
\addlinespace[3pt]
Matrix multiplication & Exact rational arithmetic with python-flint and SymPy \\
\addlinespace[2.5pt]
Autocorrelation bound & Exact rational arithmetic with python-flint and SymPy \\
\addlinespace[2.5pt]
Graphs of 73, 2,210 and 2,340 vertices & Degree and diameter with igraph and networkx \\
\addlinespace[2.5pt]
Ternary codes & Exhaustive pairwise distances \\
\addlinespace[2.5pt]
Qubit code & stim with galois \\
\addlinespace[2.5pt]
Covering array & Exhaustive coverage of all 210 six-column subsets \\
\addlinespace[2.5pt]
Quantum LDPC code & Length, dimension, check weights and a distance of at most 20 confirmed \\
\addlinespace[2.5pt]
 & Exact distance of 20 certified with dist-m4ri in both bases \\
\addlinespace[2.5pt]
 & No logical operator of weight 19 or less in a second connected-cluster search \\
\addlinespace[3pt]\cmidrule{1-2}\addlinespace[3pt]
\multicolumn{2}{@{}l@{}}{\textit{Established libraries on all 434 records}} \\
\addlinespace[3pt]
Linear codes & Exact minimum distance with GAP and GUAVA for 246 of 334 \\
\addlinespace[2.5pt]
 & Randomized distance search with QDistRnd for all 334 \\
\addlinespace[2.5pt]
Constant-weight, unrestricted codes & Minimum distance, weight and size with GAP and GUAVA \\
\addlinespace[2.5pt]
Covering designs, covering arrays & Coverage with SageMath \\
\addlinespace[2.5pt]
Qubit stabilizer codes & Distance search with QDistRnd, rank and commutation with GAP \\
\addlinespace[2.5pt]
Degree-diameter graph & Degree and diameter with networkx and igraph \\
\addlinespace[2.5pt]
Matrix multiplication & All Brent equations in exact arithmetic with python-flint \\
\addlinespace[3pt]
\bottomrule\end{tabular}
}
\end{table}

For the quantum LDPC code, dist-m4ri used its connected-cluster algorithm without symmetry assumptions, and the second connected-cluster search was written separately. dist-m4ri agreed with QDistRnd on our twelve earlier quantum candidates. Magma was not available to us, and confirmation by the table maintainers would be a stronger check.

Every construction behind the records counted here was checked again by programs written separately for that purpose, and all passed.

Section~\ref{sec:4.5} explains why we relied on exact computation rather than formal proof. The Lean kernel cannot practically enumerate the 2\textsuperscript{17} codewords of the linear code given there as an example, check a sorting network on all 2\textsuperscript{n} inputs, or compare the roughly 218 million pairs of codewords of the largest ternary code (Appendix~\ref{app:E}). Lean's mathematical library, Mathlib, defines Hamming distance and graph distance and diameter, but not covering arrays or covering designs, so several of our objects would first need formal definitions.

The kernel proof for the 2$\times$7$\times$9 scheme uses the kernel's own decision procedure and relies on no axiom beyond propositional extensionality. It took 4 minutes 22 seconds and 21.7 GB of memory, and a copy of the scheme with one coefficient changed fails. The degree and diameter of the 73-vertex graph are likely within reach as well.

A formal check offers a small trusted kernel, a statement that readers can review, and the trust that mathematicians place in machine-checked proofs. It also takes far more effort, becomes infeasible for large computations without native\_decide, and leaves the definition and novelty risks of Section~\ref{sec:4} unchanged.

\section{Selected records: sources and details}
\label{app:E}

This appendix gives the source of each record of Section~\ref{sec:10}, the family of matrix-multiplication formats, the structure of the 73-vertex graph, and the details of records not discussed in Section~\ref{sec:10}. Every record in Table~\ref{tab:9} passed both verifiers of its table and the comparison with the newest known values, and the last column of the table lists the further checks it passed.

\begin{table}[htbp]
  \centering\small
  \caption{\textbf{Selected records, their sources and further checks.}}
  \label{tab:9}
  {\footnotesize
\setlength{\tabcolsep}{3pt}
\begin{tabularx}{\linewidth}{@{}>{\raggedright\arraybackslash\hsize=1.006\hsize}X>{\raggedright\arraybackslash\hsize=1.129\hsize}X>{\raggedright\arraybackslash\hsize=1.006\hsize}X>{\raggedright\arraybackslash}p{66pt}>{\raggedright\arraybackslash}p{50pt}>{\raggedright\arraybackslash\hsize=0.859\hsize}X@{}}
\toprule\addlinespace[3pt]
\textbf{Entry} & \textbf{Best known before} & \textbf{New value} & \textbf{Experiment and compute budget} & \textbf{Agent} & \textbf{Further checks} \\
\addlinespace[3pt]\midrule\addlinespace[3pt]
Rank upper bound, 2$\times$7 by 7$\times$9 matrix multiplication & 99 (catalogue, 13 Nov 2026, 1971 construction) & 98, rational coefficients (any field of characteristic other than 3) & Main experiment, 1.5 h & Codex & python-flint, SymPy, Lean kernel proof \\
\addlinespace[3.5pt]
Six further 2$\times$m$\times$n formats (Figure~\ref{fig:19}) & Catalogue, 15 Nov 2026 & One lower in each & Follow-up, 6 h per format & Claude Code (5), Codex (1) & python-flint, SymPy \\
\addlinespace[3.5pt]
Degree-diameter, degree 5, diameter 3 & 72 (Exoo, 1998) & 73 vertices & Longer-run test, 7.5 h & Claude Code & igraph, networkx, a separate breadth-first search \\
\addlinespace[3.5pt]
Degree-diameter, degree 18 (valid for 19 and 20), diameter 3 & 1,920 (implied by the degree-16 graph), 1,958 for degree 20 (2022 table) & 2,340 vertices, 18-regular & Follow-up, 6 h & Codex & igraph, networkx \\
\addlinespace[3.5pt]
Degree-diameter, degree 17, diameter 3 & 1,920 (implied by the degree-16 graph), 1,610 (2022 table) & 2,210 vertices, 17-regular & Follow-up, 6 h & Codex & igraph, networkx \\
\addlinespace[3.5pt]
Ternary code A\textsubscript{3}(16,5) & 19,683 & 20,898 & Main experiment, 1.5 h & Claude Code & All pairwise distances, GAP with GUAVA \\
\addlinespace[3.5pt]
Qubit code [[28,19,d]] & d = 3 (upper bound 4, page of May 2024) & d = 4 & Main experiment, 1.5 h & Claude Code & stim with galois, QDistRnd \\
\addlinespace[3.5pt]
Unrestricted binary code A(28,12) & 192 (public construction, October 2026) & 193 codewords, found by two independent runs & Campaign of Section~\ref{sec:9}, first stage, 12 h & Codex & All pairwise distances \\
\addlinespace[3pt]
\bottomrule\end{tabularx}
}
\end{table}

\textbf{The 2$\times$7$\times$9 scheme and the lower bounds.} The coefficients of the first factor are integers between $-$3 and 2, the second factor includes fractions with denominators 3 and 5, and the third includes fractions with denominator 3. Rescaling the terms removes every denominator except 3, which remains in seven of the 98 terms. The same rescaling shows where the other six schemes are valid. The 2$\times$7$\times$8 scheme has integer coefficients and is valid over every field. The 2$\times$9$\times$11 scheme is valid over every field of characteristic other than 2, and the 2$\times$6$\times$12 scheme over every field of characteristic other than 3. The 2$\times$5$\times$9 scheme excludes characteristics 3 and 7, the 2$\times$5$\times$11 scheme 3 and 5, and the 2$\times$7$\times$11 scheme 3, 5, 7, 17, 19, 43 and 401. The best previous schemes have coefficients $-$1, 0 and 1 and are valid over every field \citep{perminov2026meta}, so each record holds over the rationals and over every other field where its scheme is valid. All seven matrix records respect the new lower bounds R($\langle$n,2,m$\rangle$) $\ge$ (n+2)m + n $-$ 3 for m $\ge$ n $\ge$ 4 \citep{yang2026new}, whose case n = 3 is treated in \citep{yang2026new,tsyganov2026lower}. For 2$\times$5$\times$9, 2$\times$7$\times$11, 2$\times$7$\times$8 and 2$\times$9$\times$11, as for 2$\times$7$\times$9, the previous value was exactly the 1971 count. The other 23 formats of the follow-up were not improved, a second attempt at 2$\times$7$\times$9 did not go below 98, and the formats with m = 8 or 9 yielded only one record (2$\times$9$\times$11). Small schemes of this kind are building blocks in practical fast multiplication.

\textbf{Degree-diameter baselines.} Our list of entries added degrees 17 to 20 from the only table that covers them \citep{combinatoricswiki2022degree}. Three of its four values, 1,610, 1,620 and 1,638, are below the 1,920 implied by the degree-16 graph, which shows how little these entries are maintained. We found no larger construction of diameter 3 for these degrees in the literature since 2019, in public repositories or among general constructions, whose guarantees at diameter 3 apply only to much larger degrees.

\textbf{A record that did not stand.} In the main experiment, an agent improved the value that AlphaEvolve reported in 2025 for the third autocorrelation constant of its problem list \citep{georgiev2025mathematical}, in the version with the absolute value inside the maximum, from 1.4688 to 1.4622. The value was confirmed in exact arithmetic. A search of public sources found that results posted in October 2026, in a public repository, in a certified computation and on Zenodo, had already gone below 1.4622. Under our rule that a candidate must beat the newest known value, it is therefore not a record, and it is not among the 388. The case shows why every claim must be compared with the newest public results as well as with the published tables. Once these results are taken into account, the agents beat the published value on none of the 16 AlphaEvolve problems.

\textbf{Codes.} The ternary code A\textsubscript{3}(16,5) $\ge$ 20,898 replaces 19,683 = 3\textsuperscript{9}, the size a linear code gives, with a larger nonlinear code, by 6\%. Such cases show where restricting attention to linear codes reduces efficiency. The qubit code [[28,19,4]] reaches the upper bound on the codetables.de page of May 2024, which was still unchanged at our final check, and so settles that entry.

\textbf{Quantum LDPC code.} The [[280,12,20]] code satisfies the weight-6 and connectivity constraints of IBM's bivariate-bicycle architecture \citep{bravyi2024high}. It is not counted as a record. Its figure of merit kd\textsuperscript{2}/n, 17.14, exceeds the 13.5 of the two-gross code [[288,12,18]] \citep{yoder2025tour} but not the 17.29 of a weight-6 code [[294,42,11]] that the public leaderboard \citep{unitaryfoundation2026open} listed from 11 November 2026 (Section~\ref{sec:3.1}). On that leaderboard at our final check, no code with checks of weight at most 6 has at most 280 qubits, at least 12 logical qubits and distance at least 20. A [[280,12,24]] code on that leaderboard has checks of weight 9 and a self-reported upper bound on its distance, so it does not meet the same constraints. With one ancilla per check, the new code uses 560 physical qubits against 576.

We simulated both codes with IBM's circuit-noise model, 12 syndrome rounds and the same BP-OSD decoder, and our reproduction of the two-gross code agrees with IBM's published fit. At a physical error rate of 0.004, the new code failed in 73 of 80,000 shots against 75 for the two-gross code (rate ratio 0.97, 95\% interval 0.70 to 1.34), and at 0.003 in 3 against 4. The two codes are comparable within statistical uncertainty, but a difference of about 30\% either way cannot be excluded. The syndrome schedule was the best of 12 candidates, which differed by up to a factor of 2.4, and was re-run with fresh seeds. All checks have weight 6, every qubit lies in three X and three Z checks, and the Tanner graph has thickness 2. The distance of 20 was certified with dist-m4ri in both bases using its connected-cluster algorithm, which returns the exact distance rather than the upper bound of its randomised mode. A second, separately written connected-cluster search confirmed it and found no logical operator of weight 19 or less in either basis. Lower error rates, other decoders, IBM's coupler layout and idle or leakage errors remain to be tested, and we have not tested the code on hardware. If it holds up in those tests, it would be a candidate for near-term fault-tolerant quantum memories.

\FloatBarrier
\section{Contamination and prior work}
\label{app:F}

Because the models were trained on public text, an apparent record could in principle reproduce a construction the model had seen rather than one it found. Three checks bear on this.

\textbf{Records must beat every known value.} A record must beat every value in the newest table, the public repositories and the recent papers, so a construction reproduced from any of these would at best tie and is not counted. Among the records in the code tables, 7 lay at entries for which a recent repository or paper reported a value, and in all seven the agent's value exceeded every reported one. Before any sampling, our list of open entries had also excluded the 2,038 open code-table entries that recent public claims or our own trial runs had already raised. These are the 165 linear-code entries of Section~\ref{sec:3.1} and \ref{sec:1},873 qubit-stabilizer entries.

\textbf{Success does not follow recent public results.} If agents drew on recent public results, they should succeed more often near them, yet the opposite holds. Among 1,231 runs of Opus 5.5 and GPT-6.1 Sol on linear codes, entries with a public claim within two units of length and dimension were improved less often than the others (19\% against 31\%, p = 0.005). In the model comparison Opus 5.5 and GPT-6.1 Sol improved a third of the entries with such a claim nearby and half of those without (14 of 42 and 75 of 150 runs). The older models improved 2 of 106 and 17 of 374.

\textbf{The agents' notes do not suggest recall.} References to named methods, authors or the table appear in 18\% of the notes of record runs and in 31\% of a random sample of 586 runs that set no record. Most of them name a method, such as Nurmela--\"Osterg\aa{}rd annealing or a MacWilliams check. Phrases of recall such as ``from memory'' appear in four of those runs and in no record run.

These checks cannot exclude constructions published in sources we did not search, such as older papers or journals not indexed by arXiv that the tables never recorded. An agent could also use remembered structure without saying so. What the checks show is that success does not follow the public results that the models could have seen.

\FloatBarrier
\section{Statistics and the full list of tests}
\label{app:G}

We distinguish analyses fixed in advance from those added later. Fixed in advance were success rates with 95\% Wilson intervals, the AUC of the fixed predictions with intervals from 2,000 resamples of entries, and the Brier score of the predictions against a constant prediction. They also included Fisher's exact test of the core, or of Q1 where no core was fixed, against the highest-score group, within tables and pooled, and McNemar's exact test for the paired comparisons with classical search and with the five-fold compute budget.

Added later, after an internal review, were Mantel--Haenszel tests stratified by table, with leave-one-table-out checks, Newcombe intervals for differences in rates, and the comparison of nested logistic models that tests whether attention predicts success beyond the gap to the bound. In each set of the model comparison every model attempted the same 48 entries, so differences between models are not confounded with differences between entries.

In each case we report the two-sided probability that a difference at least as large would arise by chance alone. For exact and exact stratified tests, this is the total probability of all outcomes no more likely than the one observed. We make no correction for multiple comparisons in the text. The paper reports about thirty such tests.

The central tests remain significant after a Bonferroni correction for the roughly thirty tests reported, taken as 32, which requires p $<$ 0.0016. They would also survive a correction for 100 tests. These central tests are the following.

\begin{itemize}
  \item The contrast of the core or Q1 with the highest-score group (p = 2 $\times$ 10\textsuperscript{-7}, and 6 $\times$ 10\textsuperscript{-10} without the covering tables).
  \item The trend across score groups in the code tables (p = 6 $\times$ 10\textsuperscript{-6}).
  \item The paired comparison of model versions (p = 4 $\times$ 10\textsuperscript{-9}).
  \item The added value of dips below neighbouring entries (p $\le$ 0.0005).
  \item The paired comparisons of each earlier Claude model under the newer harness with Opus 5.5 (p $\le$ 2 $\times$ 10\textsuperscript{-7}).
\end{itemize}

Several secondary results do not survive the correction, and they should be read as suggestive. Among them are the single-table contrast for unrestricted codes (p = 0.016), the five-fold compute budget (p = 0.03), the gradient within thirds of the gap (p = 0.0035) and the trend across score groups in the second batch (p = 0.004).

\FloatBarrier
\section{Additional analyses}
\label{app:H}

\begin{figure}[htbp]
  \centering
  \includegraphics[width=0.7\linewidth]{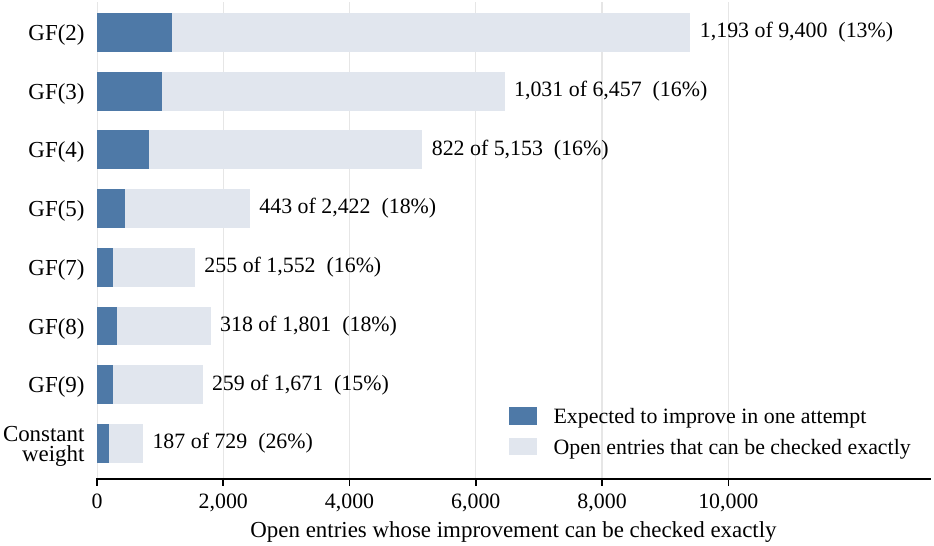}
  \caption{\textbf{Open code entries that can be checked exactly, and the number expected to improve.} Light bars are checkable entries and dark bars the number expected to improve with one session each.}
  \label{fig:21}
\end{figure}

\begin{figure}[htbp]
  \centering
  \includegraphics[width=0.75\linewidth]{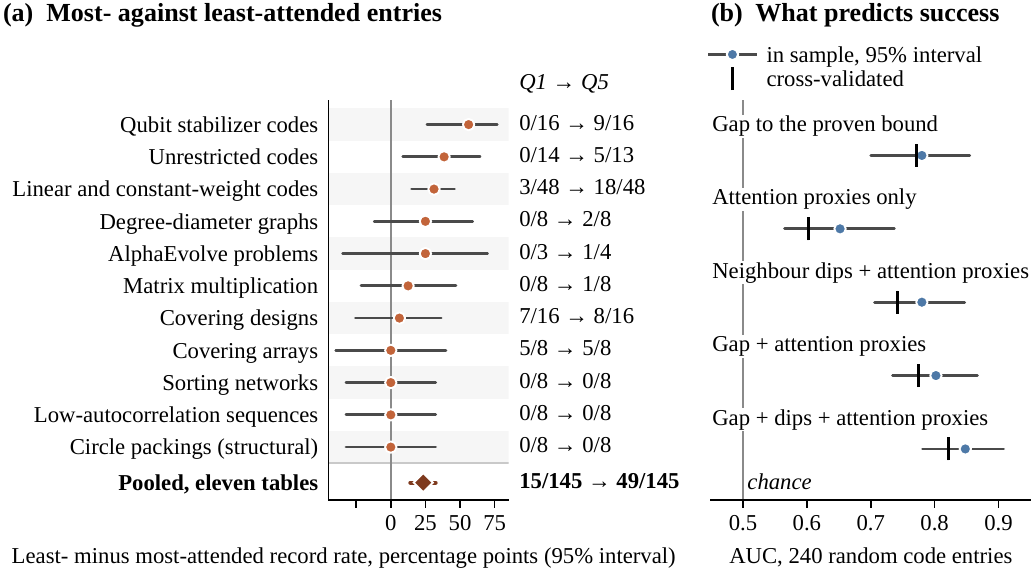}
  \caption{\textbf{Attention and the gap to the proven bound as predictors.} (a) Difference in record rate between the least- and the most-attended group of each table, with 95\% intervals. (b) AUC of each set of features measured before the runs, on the first 240 random code entries.}
  \label{fig:22}
\end{figure}

\begin{figure}[htbp]
  \centering
  \includegraphics[width=0.7\linewidth]{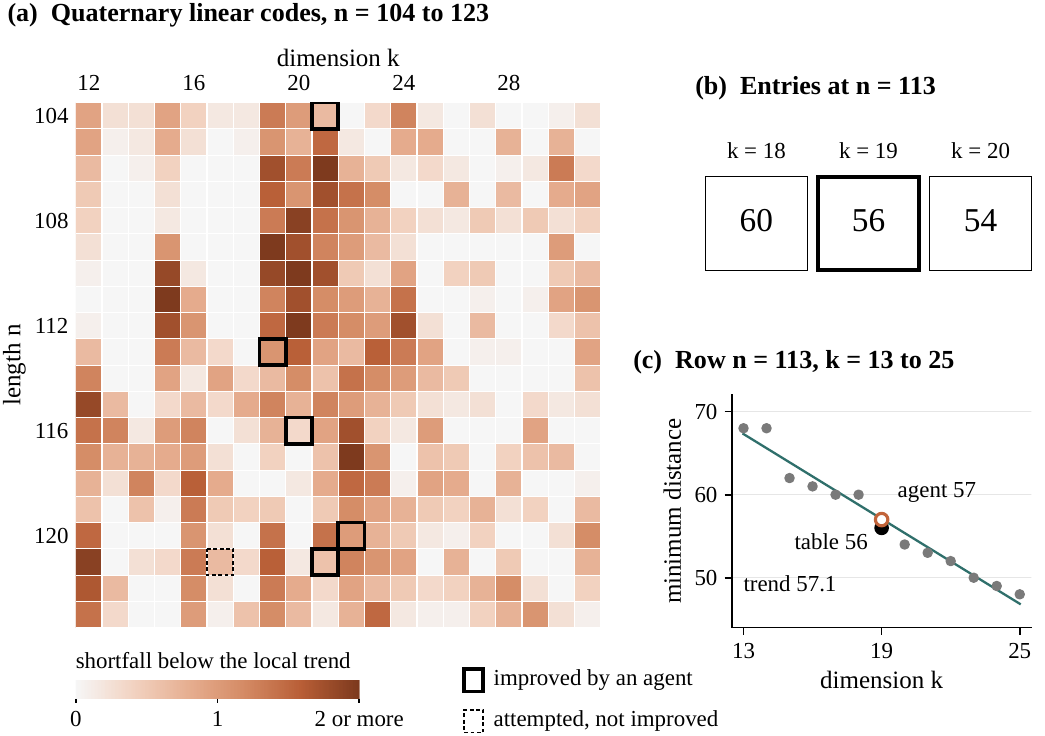}
  \caption{\textbf{A weak value below the trend of its neighbours.} (a) A slice of the quaternary linear-code table, shaded by how far each value lies below its neighbours' trend. Outlined entries were improved by an agent. (b) One improved entry, of length 113 and dimension 19, where an agent raised the minimum distance from 56 to 57. (c) The trend through its row, which predicts 57.1.}
  \label{fig:23}
\end{figure}

This appendix gives three analyses that support Sections~\ref{sec:5} and \ref{sec:6}. Figure~\ref{fig:21} estimates how many open code entries would improve with one session each (Section~\ref{sec:5.1}). Figure~\ref{fig:22} compares attention and the gap to the proven bound as predictors of success (Sections~\ref{sec:5.2} and \ref{sec:6.3}). Figure~\ref{fig:23} shows the dips below neighbouring values that enter the neglect score (Section~\ref{sec:6.3}).

The estimate in Section~\ref{sec:5.1} comes from a boosted model refitted on all 1,254 finished code-table runs. Figure~\ref{fig:21} breaks it down by table. For each linear-code table over a field GF(q), and for the constant-weight codes, the light bar counts the open entries whose improvement can be checked exactly. The dark bar gives the number that the model expects to improve with one session each. The expected share is between 13\% and 18\% in the linear-code tables and 26\% in the constant-weight table, about 4,500 of the 29,185 entries in total.

Panel (a) of Figure~\ref{fig:22} shows, table by table, the contrast of Section~\ref{sec:5.2} between the most-attended group of entries (Q1) and the least-attended group (Q5). Seven of the eleven tables have a higher record rate in Q5. The other four show no difference, and three of these have no record in either group. Pooled over the eleven tables, the difference is 23 $\pm$ 9 percentage points. Panel (b) gives the AUC of each set of features measured before the runs, on the first 240 random code entries (Section~\ref{sec:6.3}). The gap to the proven bound alone reaches 0.78, the signs of attention alone 0.65, and the gap with the neighbour dips and the signs of attention 0.85. The vertical marks give the cross-validated values.

A dip is a value that lies below the trend of the neighbouring entries in its row of the table. Panel (a) of Figure~\ref{fig:23} shades a slice of the quaternary linear-code table by this shortfall and outlines the entries that agents improved. Panels (b) and (c) show one improved entry, of length 113 and dimension 19. The table listed a minimum distance of 56, against 60 and 54 at its neighbours, and the trend through its row predicts 57.1. An agent found a code with minimum distance 57.

\FloatBarrier
\section{Data sources and licences}
\label{app:I}

Best-known values were taken from the public tables and repositories cited as \citep{grassl2026bounds,brouwer2026tables,coveringrepository2026covering,colbourn2026covering,specht2026packomania,sedoglavic2026collection}, \citep{comellas2026table,packebusch2016low,dobbelaere2026smallest}, \citep{perminov2026meta}, \citep{combinatoricswiki2022degree} and \citep{googledeepmind2026alphaevolve,perminov2026fastmatrixmultiplication,unitaryfoundation2026open,bhakar2026graphs,comellastable}, each with its access date. The covering-array values come from Internet Archive copies of Colbourn's tables, because the original site has required a sign-in since before this work began, and from the ca-tools table \citep{colbourn2026covering}. No maintained online table exists for low-autocorrelation binary sequences, so their best-known values were compiled from published papers \citep{packebusch2016low,zhang2025new,boskovic2017low,brest2022computational,dimitrov2022new,boskovic2024parallel} and from one public repository of best-known sequences \citep{boskovic2026gitlabs}. Values are cited individually as facts and no table is reproduced. The published constructions given to the agents as starting points were used only within the experiments and are not reproduced here. The AlphaEvolve results \citep{googledeepmind2026alphaevolve}, the Mendeley copy of the degree-diameter table \citep{comellastable} and the table data of ca-tools \citep{colbourn2026covering} are licensed CC BY 4.0. The matrix-multiplication schemes of \citep{perminov2026fastmatrixmultiplication} are MIT-licensed, and the sequence repository \citep{boskovic2026gitlabs} is licensed GPL-2.0, of which only best-known values were used. The other tables state no licence. The models and agent tools were used under their providers' terms.

\end{document}